\pdfoutput=1
\documentclass[11pt,letterpaper]{article}
\usepackage[margin=0.92in]{geometry}
\usepackage[T1]{fontenc}
\usepackage{lmodern,microtype}
\usepackage{amsmath,amssymb,booktabs,graphicx,multirow}
\usepackage{authblk}
\usepackage{tikz,placeins,subcaption}
\usetikzlibrary{calc,arrows.meta}
\definecolor{dfInk}{HTML}{1F2933}
\definecolor{dfSlate}{HTML}{64748B}
\definecolor{dfRule}{HTML}{CBD5E1}
\definecolor{dfBg}{HTML}{F8F9FB}
\definecolor{dfBlue}{HTML}{1B5E8A}
\definecolor{dfBlueTint}{HTML}{EDF4F8}
\definecolor{dfTerra}{HTML}{C44E2D}
\definecolor{dfTerraTint}{HTML}{FDF1ED}
\usepackage[authoryear,square,comma]{natbib}
\usepackage[hidelinks]{hyperref}
\makeatletter
\newcommand{\numberedreferences}{%
  \let\@biblabel\NAT@biblabelnum
  \let\@bibsetup\NAT@bibsetnum
}
\makeatother
\allowdisplaybreaks[2]
\newcommand{\E}{\mathbb{E}}
\newcommand{\R}{\mathbb{R}}
\newcommand{\KL}{D_{\mathrm{KL}}}
\newcommand{\sg}{\operatorname{stopgrad}}
\newcommand{\sigmoid}{\operatorname{sigmoid}}
\newcommand{\sm}{\operatorname{softmax}}
\newcommand{\N}{\mathcal N}
\newcommand\gmin{\gamma_{\min}}
\newcommand\gmax{\gamma_{\max}}
\newcommand{\Lnelbo}{\mathcal L_{\mathrm{NELBO}}}
\newcommand{\Laux}{\mathcal L_{\mathrm{aux}}}
\newcommand{\Lprior}{\mathcal L_{\mathrm{prior}}}
\hypersetup{
  pdftitle={DecoDLM: Decoupled Representations and Minimax Scheduling for Continuous Diffusion Language Models},
  pdfauthor={Jiawei Jiang, Zhaoxiang Zang, Zhengtao Yu}
}
\title{\textbf{DecoDLM: Decoupled Representations and Minimax Scheduling for Continuous Diffusion Language Models}}
\author[1,2]{Jiawei Jiang}
\author[1,2]{Zhaoxiang Zang\thanks{Corresponding author: \texttt{zhaoxiang.zang@kust.edu.cn}}}
\author[1,2]{Zhengtao Yu}
\affil[1]{Faculty of Information Engineering and Automation, Kunming University of Science and Technology, Kunming 650504, China}
\affil[2]{Key Laboratory of Artificial Intelligence in Yunnan Province, Kunming University of Science and Technology, Kunming 650504, China}
\date{}
\begin{document}
\maketitle
\begin{abstract}
Continuous diffusion language models must simultaneously evolve a continuous latent state and predict discrete tokens from bidirectional context. We introduce \textbf{DecoDLM}, a continuous diffusion language model that decouples the representations for these two roles and coordinates joint supervision across noise levels. DecoDLM maintains a low-dimensional \emph{channel embedding table} defining the Gaussian diffusion space and a high-dimensional \emph{output embedding table} parameterizing the contextual token classifier. Under the same predicted token distribution, DecoDLM computes the expected channel and output embeddings and concatenates them as a dual-table self-conditioning input. A variational objective trains both the channel table and the predictor, whereas auxiliary cross-entropy updates only the predictor, preserving channel geometry while enriching output embeddings. Because both objectives share noisy observations, DecoDLM learns the noise endpoints via the variational bound and adapts the interior sampling density via a minimax objective that minimizes the larger of the relative second moments of the diffusion loss and the joint token-classifier gradient, using uniform time quantiles of this learned density to form the generation grid. On LM1B under the aligned LangFlow protocol, our 113.3M-parameter DecoDLM achieves a continuous-time variational perplexity bound of $37.34$ compared with $44.2$ for LangFlow, and lowers GPT-2 Large generative perplexity to $78.26$ with deterministic ODE sampling and $55.28$ with DDPM ancestral sampling, compared with $92.3$ and $59.4$ for LangFlow. Diagnostic analyses further indicate that the learned schedule simultaneously lowers and balances both relative second moments relative to uniform sampling, and that the output table acquires markedly stronger lexical structure than the channel table.
\end{abstract}
\section{Introduction}

Text generation requires local token choices to remain coherent with global sequence context. Diffusion language models address this by iteratively refining predictions across all positions in parallel using bidirectional context at every denoising step~\citep{d3pm,mdlm,sedd}. In continuous diffusion language models, this refinement occurs in a continuous embedding space: at each step, a denoiser predicts token distributions from the noisy sequence and uses the resulting expected embeddings to advance the continuous state~\citep{diffusionlm,cdcd,langflow}. Consequently, the structure of the token representation governs both contextual token prediction and the geometry of the denoising trajectory.

These two roles impose directly conflicting geometric and dimensional demands on a shared embedding table. In continuous denoising, the embedding table defines the Gaussian observation channel: pairwise Euclidean distances govern how strongly token distributions overlap under noise, so tokens that are easily confused in context require wide geometric separation to remain identifiable, while a low-dimensional state space keeps denoising well-conditioned. In contextual token prediction, by contrast, cross-entropy supervision updates each token vector with the contextual hidden states in which that token appears; tokens that are interchangeable in context are therefore pulled closer together, and generalization benefits from high-dimensional semantic and syntactic structure. Forcing a single table to satisfy both objectives creates a direct tension between channel identifiability and contextual clustering. While Plaid and RePlaid learn channel embeddings solely through a variational bound~\citep{plaid,replaid}, LangFlow supervises token predictions with cross-entropy across noise levels and feeds the expected embedding back via self-conditioning~\citep{langflow}. Combining variational and classification objectives therefore raises a central question of gradient routing: which parameters should receive each form of supervision? Consistent with this conflict, RePlaid demonstrated in an ablation that propagating auxiliary cross-entropy gradients into a shared channel table disperses its geometry and degrades the variational perplexity bound~\citep{replaid}.

DecoDLM addresses this tension by decoupling the representations used for continuous diffusion and contextual prediction. The variational objective trains a compact channel embedding table $E$ that defines the observation geometry, while a high-dimensional output embedding table $S$ parameterizes the contextual token classifier and learns predictive features from classification supervision~\citep{presswolf,inan}. When a low-dimensional continuous state is combined with a wider Transformer backbone~\citep{sigma}, taking the expectation of $S$ under the predicted token distribution transmits rich predictive features to subsequent denoising steps without expanding the dimension of the continuous state.

Allocating noisy observations across noise levels during training is equally critical, because every sampled noisy sequence in DecoDLM serves two distinct tasks simultaneously: it provides an importance-weighted Monte Carlo estimate of the SNR-weighted diffusion integral, and it supplies the joint stochastic gradient from both diffusion and auxiliary cross-entropy losses to update the token classifier. Prior schedules target only a single criterion, allocating samples by variational-bound estimator variance~\citep{vdm,replaid}, token information gain~\citep{langflow}, or gradient variance alone~\citep{kimtime}. Under joint supervision, however, the two tasks place mismatched demands on the sampling density: the diffusion loss is weighted by the signal-to-noise ratio, whereas auxiliary cross-entropy acts across the entire denoising path and drives large classifier gradients where discrete token disambiguation is most uncertain. Optimizing the sampling density for the diffusion loss alone can therefore starve high-variance classifier regimes, while optimizing for classifier gradients alone can inflate importance weights where the diffusion loss is large, destabilizing the variational bound estimate. Coordinating both tasks requires a single sampling density that controls estimator variance for the diffusion integral and the joint classifier update simultaneously, despite their different units and noise-level profiles.

We introduce DecoDLM with three main contributions:
\begin{enumerate}
\item \textbf{Decoupled representations with dual-table self-conditioning.} DecoDLM decouples token representations into a channel embedding table $E$ for the continuous diffusion space and an output embedding table $S$ for the contextual token classifier. The variational objective trains both $E$ and the predictor, whereas auxiliary cross-entropy updates only the predictor, including $S$. From a single predicted token distribution, the model computes both the expected channel embedding and the expected output embedding and concatenates them as the self-conditioning input for the next denoising step.
\item \textbf{Minimax second-moment scheduling for joint supervision.} On shared noisy observations, we define the joint classifier gradient as the weighted sum of diffusion and auxiliary cross-entropy gradients on the token classifier $(S,b)$. While the variational objective learns the noise endpoints, the interior sampling density is learned online by minimizing the larger of the uniform-normalized second moments for the diffusion loss and the joint classifier gradient. Uniform time quantiles of this learned density directly define the generation grid.
\item \textbf{Empirical evaluation and diagnostic analysis on LM1B.} Under the aligned LM1B protocol of \citet{langflow}, our 113.3M-parameter DecoDLM achieves lower perplexity upper bounds than 130M-parameter LangFlow under both evaluation methods---$37.34$ versus $44.2$ variational perplexity and $39.70$ versus $45.3$ chain-rule ODE perplexity---and lowers GPT-2 Large generative perplexity to $78.26$ under deterministic ODE sampling and $55.28$ under DDPM ancestral sampling, with lower fixed-temperature generative perplexity across sampling budgets. Diagnostic analyses further show that the learned schedule simultaneously lowers and closely balances both relative second moments relative to uniform sampling, and that the channel and output tables specialize into distinct geometric and lexical spaces.
\end{enumerate}

\section{Preliminaries}
We index noise levels by the log noise-to-signal ratio (log-NSR) $\gamma$ and define the path coordinate $a=\sqrt{\mathrm{SNR}}=e^{-\gamma/2}$, which increases along the denoising direction. Throughout, all logarithms are natural, $\|\cdot\|_2$ denotes the Euclidean norm for vectors, and $\|\cdot\|_F$ denotes the Frobenius norm for matrices.
\subsection{Token prediction and self-conditioning}\label{sec:velocity}
Let $X=(X_1,\ldots,X_L)$ denote a sequence of $L$ tokens from a vocabulary of size $V$. The channel embedding table $E\in\R^{V\times d_e}$ maps $X$ to $\mathbf{x}=E[X]\in\R^{L\times d_e}$ with rows $e_{X_i}$, constrained to equal signal power $\|e_v\|_2^2=d_e$ for all $v\in\{1,\ldots,V\}$. At noise level $\gamma=\log(\sigma_\gamma^2/\alpha_\gamma^2)=-\log\mathrm{SNR}$, the forward corruption produces noisy embeddings~\citep{vdm,replaid}
\begin{equation}\label{df:1}
 \mathbf{z}_\gamma=\alpha_\gamma \mathbf{x}+\sigma_\gamma\boldsymbol{\varepsilon},\qquad \boldsymbol{\varepsilon}\sim\N(0,I),
\end{equation}
where $\alpha_\gamma^2=(1+e^\gamma)^{-1}$ and $\sigma_\gamma^2=1-\alpha_\gamma^2$ are strictly positive. All positions in a sequence share a single noise level $\gamma$ drawn independently of $X$, with $\boldsymbol{\varepsilon}$ independent of both. Let $q_i(v)=P_E(X_i=v\mid \mathbf{z}_\gamma,\gamma)$ and $p_i(v)=p_\phi(X_i=v\mid\mathbf{z}_\gamma,\gamma,\chi;E)$ denote the true posterior and denoiser-predicted probabilities of token $v$ at position $i$, where $\phi$ collects the predictor parameters and $\chi$ is the self-conditioning input (set to zero when disabled).

In normalized coordinates $\mathbf{y}_a=\mathbf{z}_\gamma/\sigma_\gamma=a\mathbf{x}+\boldsymbol{\varepsilon}$, the conditional expectation of $\mathbf{x}$ given $\mathbf{z}_\gamma$ defines the probability-flow velocity field transporting the marginal densities along $a$~\citep{lipman} (\hyperref[app:velocity]{Appendix A.1}):
\begin{equation}\label{df:17}
 [v_a(\mathbf{y}_a)]_i=\E[e_{X_i}\mid \mathbf{z}_\gamma,\gamma]
 =\sum_{v=1}^V q_i(v)e_v=q_iE .
\end{equation}
Stacking $q_i$ and $p_i$ row-wise into matrices $q,p\in\R^{L\times V}$, the denoiser estimates the true velocity $m=qE$ by the expected channel embedding $pE$. Self-conditioning supplies a previous denoiser prediction as an auxiliary conditioning input~\citep{analogbits,sed}; for instance, LangFlow conditions the denoiser on the previously predicted expected embedding alongside the current noisy state~\citep{langflow}.
\subsection{Token cross-entropy and the variational objective}
At a fixed noise level $\gamma$, let $\E_\gamma$ denote expectation over data, Gaussian noise, and any independent predictor randomness; we omit the fixed $\gamma$ from conditional entropy notation. Decomposing the per-position token cross-entropy $\ell_i=-\log p_i(X_i)$ into conditional entropy and posterior KL divergence and averaging over positions gives
\begin{equation}\label{df:8}
 C(\gamma)=\frac1L\sum_{i=1}^L\E_\gamma\ell_i
 =\frac1L\sum_{i=1}^L H(X_i\mid \mathbf{z}_\gamma)+K(\gamma),\quad
 K(\gamma)=\frac1L\sum_{i=1}^L\E_\gamma\KL(q_i\Vert p_i).
\end{equation}
For a fixed channel table $E$, the conditional entropy depends solely on the data distribution and observation channel, so minimizing $C(\gamma)$ is equivalent to minimizing the posterior mismatch $K(\gamma)$~\citep{gneiting,tibf}.

Whereas $C(\gamma)$ evaluates token prediction at a single noise level, the variational objective governs the entire denoising process over noise endpoints $\gmin<\gmax$. Under a standard Gaussian prior, a Markovian reverse kernel conditioned on the current state (with zero or same-time self-conditioning), and factorized tokenwise decoding, the per-token negative evidence lower bound (NELBO) is~\citep{vdm,plaid,replaid}
\begin{equation}\label{df:10}
 \Lnelbo=\Lprior(\gmax)+C(\gmin)+\int_{\gmin}^{\gmax} D(\gamma)\,d\gamma .
\end{equation}
Under $\|e_v\|_2^2=d_e$, $\Lprior(\gmax)=-d_e\log(\sigma_{\gmax}^2)/2$ is the prior KL divergence at the high-noise endpoint, $C(\gmin)$ is the reconstruction cross-entropy at the low-noise endpoint, and the diffusion integrand is the SNR-weighted squared velocity error
\begin{equation}\label{df:12}
 D(\gamma)=\frac{e^{-\gamma}}{2L}\E_\gamma\|\mathbf{x}-pE\|_F^2 .
\end{equation}
\hyperref[app:reverse]{Appendices A.2} and \hyperref[app:decomp]{A.3} derive the reverse Gaussian transitions and information-theoretic decomposition of \eqref{df:10}. Note that \eqref{df:10} holds for a current-state Markovian reverse kernel, whereas multi-step generation reuses the preceding step's self-conditioning input (Section~\ref{sec:schedule}).
\subsection{Noise scheduling and importance sampling}
The endpoints $(\gmin,\gmax)$ specify the integration domain of \eqref{df:10}, while the sampling density $w(\gamma)>0$ on $[\gmin,\gmax]$ controls how training samples are allocated across noise levels. Inverse-density weighting expresses the diffusion integral as an unbiased expectation~\citep{vdm,nichol2021improved}:
\[\int_{\gmin}^{\gmax} D(\gamma)\,d\gamma=\E_{\gamma\sim w}\!\left[\frac{D(\gamma)}{w(\gamma)}\right].\]
For fixed model parameters and endpoints, changing $w$ preserves the expectation of the weighted estimator. Because variance equals the second moment minus the squared mean, reducing the second moment of an importance-weighted estimator directly reduces its variance.

\section{DecoDLM}
\begin{figure}[!t]
\centering
\definecolor{dfInk}{HTML}{1F2933}%
\definecolor{dfSlate}{HTML}{64748B}%
\definecolor{dfRule}{HTML}{CBD5E1}%
\definecolor{dfBg}{HTML}{F8F9FB}%
\definecolor{dfBlue}{HTML}{1B5E8A}%
\definecolor{dfBlueTint}{HTML}{EDF4F8}%
\definecolor{dfTerra}{HTML}{C44E2D}%
\definecolor{dfTerraTint}{HTML}{FDF1ED}%
\begin{tikzpicture}[font=\sffamily\fontsize{8.2}{9.6}\selectfont,text=dfInk,
  line width=.65pt,>={Stealth[length=4.0pt,width=3.0pt]},
  box/.style={draw=dfInk!48,fill=white,rounded corners=1.6pt,inner sep=2.6pt,align=center},
  objbox/.style={draw=dfInk!78,fill=white,rounded corners=1.8pt,inner sep=2.6pt,align=center,line width=.78pt},
  ebox/.style={draw=dfBlue!82,fill=dfBlueTint,rounded corners=1.6pt,inner sep=2.6pt,align=center},
  sbox/.style={draw=dfTerra!82,fill=dfTerraTint,rounded corners=1.6pt,inner sep=2.6pt,align=center},
  sec/.style={anchor=west,text=dfInk,font=\sffamily\fontsize{8.5}{9.8}\selectfont\bfseries,inner sep=0pt},
  flow/.style={->,draw=dfInk,rounded corners=2pt,line width=.88pt},
  eflow/.style={->,draw=dfBlue,rounded corners=2pt,line width=.92pt},
  sflow/.style={->,draw=dfTerra,rounded corners=2pt,line width=.92pt},
  cond/.style={->,draw=dfSlate,densely dashed,rounded corners=2pt,line width=.70pt},
  lbl/.style={font=\sffamily\fontsize{7.2}{8.4}\selectfont,text=dfSlate,inner sep=1.2pt,align=center},
  grp/.style={fill=dfBg,draw=dfRule,rounded corners=3pt,line width=.55pt}]
% Strict color semantics: Blue = Channel table E only; Red = Output table S only; Black/Gray = shared modules & both objectives
% Matrix glyphs: narrow E (V x d_e) vs wide S (V x d_s)
\def\dfmatE#1#2{%
 \begin{scope}[shift={(#1,#2)}]
 \foreach \row/\sh in {0/28,1/64,2/42,3/82}{
  \foreach \col in {0,1}{
   \fill[dfBlue!\sh] (.15*\col,.145*\row) rectangle ++(.126,.12);}}
 \end{scope}}
\def\dfmatS#1#2{%
 \begin{scope}[shift={(#1,#2)}]
 \foreach \row/\sh in {0/26,1/60,2/82}{
  \foreach \col in {0,1,2,3,4}{
   \fill[dfTerra!\sh] (.14*\col,.14*\row) rectangle ++(.118,.116);}}
 \end{scope}}
% Stopgrad cross glyph (neutral charcoal, never red)
\def\dfsgx#1#2{%
 \draw[dfInk,line width=.95pt] (#1-.095,#2-.095)--(#1+.095,#2+.095);
 \draw[dfInk,line width=.95pt] (#1-.095,#2+.095)--(#1+.095,#2-.095);}

% =========================================================================
% PANEL (a): Bottom-up twin-tower denoiser & dual-table self-conditioning
% =========================================================================
\node[sec] at (0.04,8.96) {(a) Decoupled denoiser and dual-table self-conditioning};

% ---- Bottom forward-channel layer ----
\node[ebox,minimum width=26.5mm,minimum height=11.4mm] (x) at (1.38,0.65) {};
\dfmatE{0.22}{0.36}
\node[font=\sffamily\fontsize{8.0}{9.2}\selectfont] at (1.62,0.82) {Channel $E[X]$};
\node[lbl,text=dfBlue] at (1.62,0.36) {$\|e_v\|_2{=}\sqrt{d_e}$};

\node[box,minimum width=27.5mm,minimum height=11.4mm] (z) at (4.65,0.65)
 {Noisy state\\[-1pt]$\mathbf{z}_\gamma=\alpha_\gamma\mathbf{x}+\sigma_\gamma\boldsymbol{\varepsilon}$};
\draw[eflow] (x.east)--node[above,lbl,text=dfBlue] {$\mathbf{x}$} (z.west);

% ---- Central noise schedule spine (planar hub: zero wire crossings) ----
\node[box,minimum width=20.6mm,minimum height=10.6mm,font=\sffamily\fontsize{7.8}{9.0}\selectfont] (sched) at (4.08,2.55)
 {Noise schedule\\[-1pt]$t\mapsto\gamma(t)$};
\draw[cond] (sched.south)--node[right,lbl] {$\gamma$} (4.08,1.22);

% ---- Left tower: low-dimensional analytic channel branch (Blue) ----
\node[ebox,minimum width=27.2mm,minimum height=22.4mm] (g) at (1.50,4.80) {};
\dfmatE{0.72}{5.08}
\node[font=\sffamily\fontsize{8.2}{9.2}\selectfont\bfseries,text=dfBlue,anchor=west] at (1.16,5.50) {$E$};
\node[lbl,text=dfBlue,anchor=west] at (1.16,5.16) {$V\times d_e$};
\node[font=\sffamily\fontsize{7.9}{9.0}\selectfont] at (1.50,4.58) {Local Gaussian logit};
\node[font=\sffamily\fontsize{8.4}{9.4}\selectfont] at (1.50,4.04) {$g_i=\frac{\alpha_\gamma}{\sigma_\gamma^2}\,z_i E^\top$};

% Noisy state z_i -> Left tower (blue) & Right tower (black)
\draw[eflow] (3.48,1.22)--(3.48,1.56)--(1.50,1.56)--(g.south);
\node[lbl,text=dfBlue,left] at (1.46,2.55) {$z_i$};

% ---- Right tower: high-dimensional contextual predictor (Input proj -> DiT -> S) ----
\node[box,minimum width=24.0mm,minimum height=11.6mm] (proj) at (6.90,2.35) {};
\node[font=\sffamily\fontsize{7.8}{9.0}\selectfont\bfseries] at (6.90,2.62) {Input proj.};
\node[lbl] at (6.90,2.08) {$z_i,\;\zeta_\gamma,\;\chi_i\to\tilde r_i$};
\draw[flow] (z.east)-|(proj.south);
\node[lbl,text=dfInk,right] at (6.94,1.32) {$z_i$};

\foreach \off in {.09,.045,0}{
 \draw[draw=dfInk!50,fill=white,rounded corners=1.6pt]
 (5.70+\off,3.53+\off) rectangle (8.10+\off,4.83+\off);}
\node[font=\sffamily\fontsize{8.2}{9.2}\selectfont\bfseries] at (6.90,4.42) {DiT Backbone};
\node[lbl] at (6.90,3.88) {$u_i=f_i(\tilde r,\zeta_\gamma)$};
\draw[flow] (proj.north)--node[right,lbl,text=dfInk] {$\tilde r$} (6.90,3.53);

\node[sbox,minimum width=24.0mm,minimum height=13.4mm] (shead) at (6.90,5.96) {};
\dfmatS{5.94}{6.02}
\node[font=\sffamily\fontsize{8.2}{9.2}\selectfont\bfseries,text=dfTerra,anchor=west] at (6.76,6.33) {$S$};
\node[lbl,text=dfTerra,anchor=west] at (6.76,6.04) {$V\times d_s$};
\node[font=\sffamily\fontsize{8.1}{9.2}\selectfont] at (6.90,5.58) {$u_i S^\top + b$};
\draw[flow] (6.90,4.92)--node[right,lbl,text=dfInk] {$u_i$} (shead.south);

% Dashed noise-conditioning wires radiating from central schedule (0 crossings)
\draw[cond] (sched.east|-proj.west)--node[above,lbl] {$\zeta_\gamma$} (proj.west);
\draw[draw=dfSlate,densely dashed,line width=.70pt] (sched.north)--(4.08,4.80);
\draw[cond] (4.08,4.18)--node[above,lbl] {$\zeta_\gamma$} (5.70,4.18);
\draw[cond] (4.08,4.80)--node[above,lbl] {$\alpha_\gamma/\sigma_\gamma^2$} (g.east);

% ---- Top readout row: logit sum -> Softmax -> p_i ----
\node[circle,draw=dfInk,fill=white,inner sep=1.6pt,line width=.82pt] (plus) at (4.08,7.80) {$+$};
\draw[eflow] (g.north)|-node[above,lbl,text=dfBlue,pos=.76] {$g_i$} (plus.west);
\draw[sflow] (shead.north)--(6.90,7.00)--(4.08,7.00)--(plus.south);

\node[box,minimum width=18.2mm,minimum height=7.8mm] (sm) at (6.90,7.80) {Softmax};
\draw[flow] (plus.east)--node[above,lbl,text=dfInk] {$\mathbf{o}_i$} (sm.west);

\node[box,minimum width=22.4mm,minimum height=12.4mm] (pbox) at (9.68,7.80) {};
\draw[flow] (sm.east)--(pbox.west);
\foreach \k/\h in {0/.11,1/.24,2/.09,3/.54,4/.18,5/.33,6/.10,7/.14}{
 \fill[dfInk!72] (8.83+.21*\k,7.74) rectangle ++(.15,\h);}
\draw[dfInk!45,line width=.5pt] (8.76,7.71)--(10.58,7.71);
\node[font=\sffamily\fontsize{8.3}{9.2}\selectfont] at (9.68,7.42) {$p_i$};

% ---- Far-right dual-table self-conditioning return loop ----
\draw[dfInk,line width=.88pt] (pbox.south)--(9.68,6.64);
\fill[dfInk] (9.68,6.64) circle (1.45pt);

\node[ebox,minimum width=11.6mm,minimum height=10.6mm] (pe) at (9.02,5.60) {};
\node[font=\sffamily\fontsize{8.0}{9.0}\selectfont,text=dfBlue] at (9.02,5.84) {$p_i E$};
\foreach \q/\sh in {0/30,1/78,2/50}{
 \fill[dfBlue!\sh] (8.76+.18*\q,5.22) rectangle ++(.14,.28);}

\node[sbox,minimum width=11.6mm,minimum height=10.6mm] (ps) at (10.34,5.60) {};
\node[font=\sffamily\fontsize{8.0}{9.0}\selectfont,text=dfTerra] at (10.34,5.84) {$p_i S$};
\foreach \q/\sh in {0/28,1/66,2/42,3/84,4/52}{
 \fill[dfTerra!\sh] (9.90+.18*\q,5.22) rectangle ++(.14,.28);}

\draw[eflow] (9.68,6.64)-|(pe.north);
\draw[sflow] (9.68,6.64)-|(ps.north);

\node[box,minimum width=24.8mm,minimum height=11.8mm] (cat) at (9.68,3.88) {};
\node[font=\sffamily\fontsize{7.4}{8.6}\selectfont] at (9.68,4.24) {Concatenate};
\node[font=\sffamily\fontsize{8.0}{9.0}\selectfont] at (9.68,3.86) {$[\textcolor{dfBlue}{p_i E};\textcolor{dfTerra}{p_i S}]$};
\foreach \q/\sh in {0/32,1/78,2/52}{
 \fill[dfBlue!\sh] (8.83+.15*\q,3.41) rectangle ++(.122,.22);}
\foreach \q/\sh in {0/28,1/66,2/42,3/84,4/52,5/72,6/36}{
 \fill[dfTerra!\sh] (9.31+.15*\q,3.41) rectangle ++(.122,.22);}
\draw[eflow] (pe.south)--(pe.south|-cat.north);
\draw[sflow] (ps.south)--(ps.south|-cat.north);

% Feedback arrow into Input proj.
\draw[cond,line width=.88pt,draw=dfInk!72] (cat.south)|-(proj.east);
\node[lbl,text=dfInk,anchor=south] at (8.88,2.38) {$\chi_i$};
% Self-conditioning mode annotation in clean open bottom-right space
\node[font=\sffamily\fontsize{7.0}{8.2}\selectfont\bfseries,text=dfInk,anchor=west] at (8.16,1.66)
 {Self-cond. ($\chi_i\in\R^{d_e+d_s}$)};
\node[font=\sffamily\fontsize{6.7}{8.2}\selectfont,text=dfSlate,anchor=west,align=left] at (8.16,0.82)
 {Train (pass 2):\\
  $\sg([p_i^{(0)}E;\,p_i^{(0)}S])$\\
  Sample: prior node};

% =========================================================================
% PANEL (b): Top-down asymmetric gradient routing (exact visual of Eq. 12)
% =========================================================================
\node[sec] at (11.40,8.96) {(b) Asymmetric gradient routing};
\draw[grp] (11.40,0.08) rectangle (16.40,8.42);

% Neutral top objectives (strictly NO blue/red color on losses!)
\node[objbox,minimum width=19.8mm,minimum height=10.4mm] (lnelbo) at (12.60,7.64)
 {\textbf{$\Lnelbo$}\\[-1pt]{\fontsize{6.8}{7.8}\selectfont\color{dfSlate}Variational}};
\node[objbox,minimum width=19.8mm,minimum height=10.4mm] (laux) at (15.20,7.64)
 {\textbf{$\lambda\,\Laux$}\\[-1pt]{\fontsize{6.8}{7.8}\selectfont\color{dfSlate}Auxiliary CE}};

% Subtle group frame around predictor phi = (theta, S, b)
\draw[draw=dfSlate!55,densely dashed,fill=white!55,rounded corners=2.4pt,line width=.55pt]
 (12.42,2.04) rectangle (15.38,4.34);
\node[font=\sffamily\fontsize{6.7}{7.8}\selectfont,text=dfSlate,fill=dfBg,inner sep=1.5pt]
 at (13.90,4.34) {Predictor $\phi=(\theta,S,b)$};

% Four parameter groups stacked cleanly along center spine (identical exact width!)
\node[ebox,text width=24.2mm,minimum height=8.4mm,font=\sffamily\fontsize{7.7}{8.8}\selectfont] (pE) at (13.90,6.26)
 {Channel table $\textcolor{dfBlue}{E}$};
\node[box,text width=24.2mm,minimum height=8.4mm,font=\sffamily\fontsize{7.7}{8.8}\selectfont] (pgam) at (13.90,5.12)
 {Endpoints $\gmin,\gmax$};
\node[box,text width=24.2mm,minimum height=8.4mm,font=\sffamily\fontsize{7.7}{8.8}\selectfont] (pth) at (13.90,3.64)
 {Backbone $\theta$};
\node[sbox,text width=24.2mm,minimum height=8.4mm,font=\sffamily\fontsize{7.7}{8.8}\selectfont] (pS) at (13.90,2.54)
 {Output head $(\textcolor{dfTerra}{S},b)$};

% Left gradient rail from L_NELBO: updates ALL 4 groups
\draw[draw=dfInk,line width=.90pt] (11.76,7.12)--(11.76,2.54);
\draw[flow] (11.76,6.26)--(pE.west);
\draw[flow] (11.76,5.12)--(pgam.west);
\draw[flow] (11.76,3.64)--(pth.west);
\draw[flow] (11.76,2.54)--(pS.west);

% Right gradient rail from lambda L_aux: stopgrad to E and endpoints, updates phi = (theta, S, b)
\draw[draw=dfInk,line width=.90pt] (16.04,7.12)--(16.04,2.54);
\draw[draw=dfSlate,densely dashed,line width=.78pt] (16.04,6.26)--(15.56,6.26);
\dfsgx{15.56}{6.26}
\draw[draw=dfSlate,densely dashed,line width=.78pt] (16.04,5.12)--(15.56,5.12);
\dfsgx{15.56}{5.12}
\draw[flow] (16.04,3.64)--(pth.east);
\draw[flow] (16.04,2.54)--(pS.east);

% Compact bottom key & Eq. (12) summary
\draw[draw=dfRule,fill=white,rounded corners=2pt,line width=.55pt]
 (11.62,0.26) rectangle (16.18,1.80);
\draw[flow] (11.84,1.48)--(12.34,1.48);
\node[font=\sffamily\fontsize{7.0}{8.0}\selectfont,anchor=west] at (12.40,1.48) {gradient};
\draw[draw=dfSlate,densely dashed,line width=.78pt] (13.94,1.48)--(14.34,1.48);
\dfsgx{14.34}{1.48}
\node[font=\sffamily\fontsize{7.0}{8.0}\selectfont,anchor=west] at (14.52,1.48) {$\sg$};
\draw[dfRule,line width=.45pt] (11.78,1.22)--(16.02,1.22);
\node[font=\sffamily\fontsize{7.2}{8.4}\selectfont,align=center] at (13.90,0.72)
 {$G_{\tilde E}=\partial_{\tilde E}^{\rm sg}\Lnelbo$\\[1pt]
  $G_\phi=\partial_\phi^{\rm sg}\Lnelbo+\lambda\partial_\phi^{\rm sg}\Laux$};
\end{tikzpicture}
\caption{DecoDLM architecture and asymmetric gradient routing. \textbf{(a)} Bottom-up denoiser and dual-table self-conditioning: the noisy state $\mathbf{z}_\gamma$ enters a low-dimensional analytic channel branch (\textcolor{dfBlue}{blue}, producing local Gaussian logit $g_i$) in parallel with a high-dimensional contextual predictor (Input proj., DiT Backbone, and \textcolor{dfTerra}{red} output table $S$ producing $u_iS^\top+b$). Summing both logits yields $p_i$, whose expected channel embedding $\textcolor{dfBlue}{p_iE}$ and output embedding $\textcolor{dfTerra}{p_iS}$ are concatenated into $\chi_i$ for the next pass (with $\sg$ over $[p_i^{(0)}E;p_i^{(0)}S]$ during training, matching \eqref{df:5}) or next sampling node. \textbf{(b)} Asymmetric gradient routing~\eqref{df:21}: both training objectives ($\Lnelbo$ and $\lambda\Laux$) appear in black and gray. $\Lnelbo$ updates all parameters ($\textcolor{dfBlue}{E}$, noise endpoints, and predictor $\phi$), whereas $\lambda\Laux$ updates only $\phi=(\theta,\textcolor{dfTerra}{S},b)$ and stops gradients into $\textcolor{dfBlue}{E}$ and the noise endpoints.}\label{fig:architecture}
\end{figure}
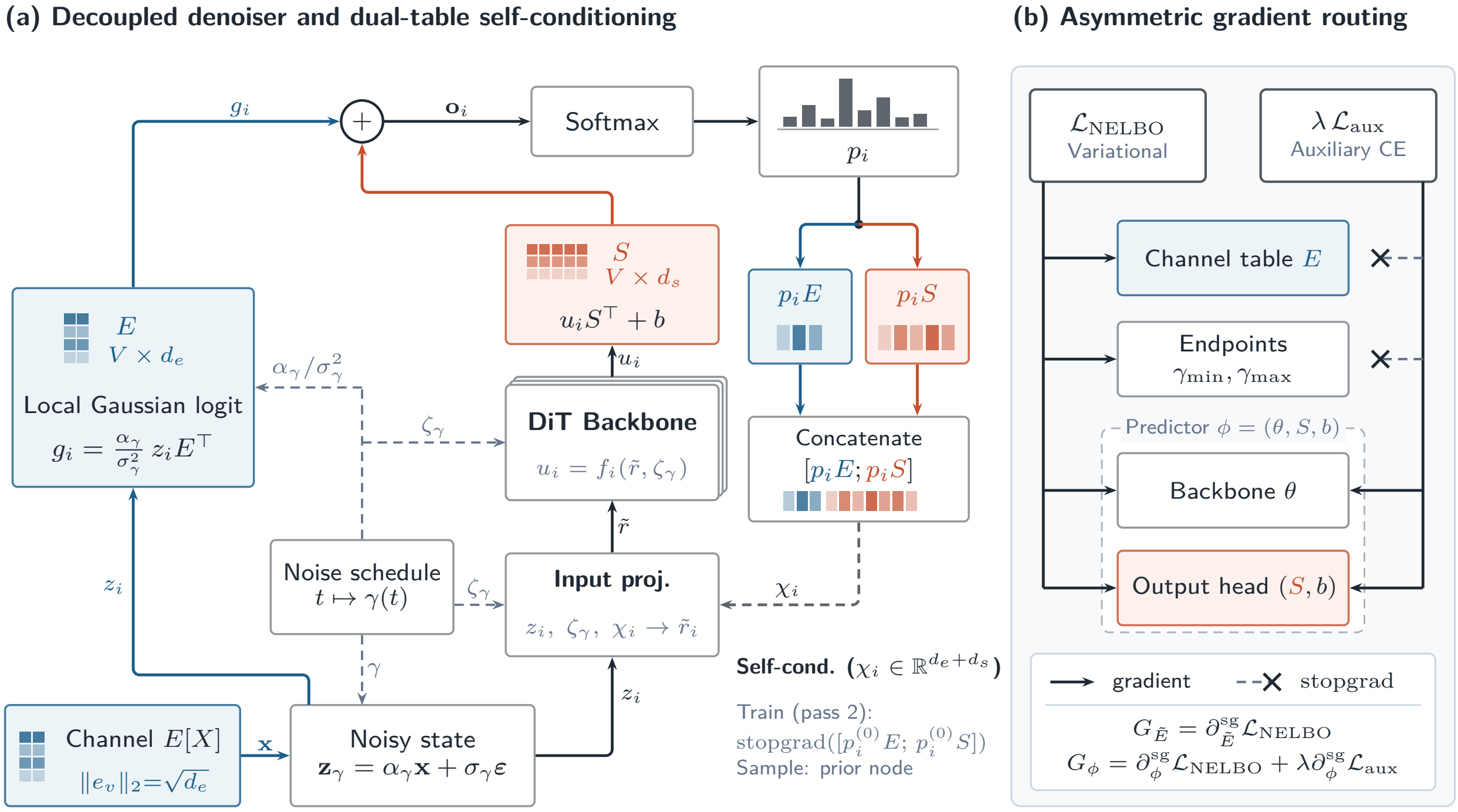

DecoDLM combines local Gaussian channel matching with bidirectional sequence context to predict token distributions, then feeds the expectations of both embedding tables back to the denoiser as a dual-table self-conditioning input (Figure~\ref{fig:architecture}). Section~\ref{sec:tables} presents the decoupled representation architecture and asymmetric gradient routing; Section~\ref{sec:schedule} develops the minimax second-moment schedule for joint supervision and its corresponding generation grid.

\subsection{Decoupled representations and dual-table self-conditioning}\label{sec:tables}
\subsubsection{Channel and output embedding tables}
DecoDLM decouples token logits into a local observation term governed by the channel embedding table $E\in\R^{V\times d_e}$ and a bidirectional sequence term governed by the output embedding table $S\in\R^{V\times d_s}$. We parameterize $E$ by row-normalizing an unconstrained trainable matrix $\tilde E$ so that $e_v=\sqrt{d_e}\,\tilde e_v/\|\tilde e_v\|_2$. Writing $z_i$ for row $i$ of $\mathbf{z}_\gamma$, equal row norms imply that only the cross term in the Gaussian log likelihood $-\|z_i-\alpha_\gamma e_v\|_2^2/(2\sigma_\gamma^2)$ from \eqref{df:1} depends on $v$, giving the local logit
\begin{equation}\label{df:2}
 g_i(v)=\frac{\alpha_\gamma}{\sigma_\gamma^2}z_i e_v^\top,
 \qquad\text{or in vector form}\qquad
 g_i=\frac{\alpha_\gamma}{\sigma_\gamma^2}z_i E^\top\in\R^{1\times V}.
\end{equation}
Let $s_v$ denote row $v$ of $S\in\R^{V\times d_s}$. Three bias-free linear projections map the noisy embedding $z_i$, self-conditioning input $\chi_i$, and sinusoidal noise encoding $\zeta_\gamma$ into the shared $d_s$-dimensional residual stream~\citep{replaid}. Stacking $\tilde r=(\tilde r_1,\ldots,\tilde r_L)\in\R^{L\times d_s}$, the diffusion Transformer backbone $f$ processes $\tilde r$ across the sequence while modulating each block with $\zeta_\gamma$ to produce contextual representations $u_i$. Summing the local logit $g_i$ and contextual logit $u_iS^\top+b$ yields the token logits $\mathbf{o}_i=g_i+u_iS^\top+b$ and predicted distribution
\begin{equation}\label{df:3}
 \tilde r_i=W_{\rm in}(z_i)+W_{\rm sc}(\chi_i)+W_\gamma(\zeta_\gamma),\quad
 u_i=f_i(\tilde r,\zeta_\gamma),\quad p_i=\sm(g_i+u_iS^\top+b).
\end{equation}
Here $b\in\R^{1\times V}$ is the vocabulary bias, $(S,b)$ constitutes the token classifier, and $\phi=(\theta,S,b)$ collects all predictor parameters, with $\theta$ comprising the backbone $f$ and the three input projections; architectural and initialization details appear in \hyperref[app:exp-train]{Appendix E.2}. Under the token cross-entropy $\ell_i$ from \eqref{df:8} with $\chi_i$ held fixed, the gradient with respect to $s_v$ is
\begin{equation}\label{df:7}
 \nabla_{s_v}\ell_i=(p_i(v)-\mathbf1\{X_i=v\})u_i .
\end{equation}
Because $s_v$ is shared across all sequences and positions, prediction residuals across diverse contexts $u_i$ accumulate into $s_v$, encouraging it to encode semantic and syntactic features predictive of token $v$.

\subsubsection{Dual-table self-conditioning from token predictions}\label{sec:feedback}
To preserve uncertainty over candidate tokens across denoising steps without committing to a single discrete token, DecoDLM computes the expected channel and output embeddings under the same predicted distribution $p_i$:
\begin{equation}\label{df:4}
 p_iE=\sum_{v=1}^V p_i(v)e_v,\qquad p_iS=\sum_{v=1}^V p_i(v)s_v .
\end{equation}
Here $p_iE$ estimates the continuous velocity, whereas $p_iS$ summarizes the output embedding features of the candidate tokens. Specifically, for any future context vector $h\in\R^{1\times d_s}$, the contextual logit in \eqref{df:3} satisfies
\[
 \sum_{v=1}^V p_i(v)\,h s_v^\top=h(p_iS)^\top .
\]
Hence, even as the sequence context evolves to a new representation $h$ at the next denoising step, $p_iS$ suffices to evaluate the expected contextual compatibility of the preceding candidate distribution with $h$. Concatenating $p_iE$ and $p_iS$ transmits both geometric velocity and high-dimensional output features to the next step.

During training, we apply self-conditioning to a subset of sequences sampled uniformly without replacement in each microbatch (\hyperref[app:exp-train]{Appendix E.2}). For each selected sequence, a first pass with zero self-conditioning produces $p^{(0)}$, and a second pass at the same $(\mathbf{z}_\gamma,\gamma)$ receives
\begin{equation}\label{df:5}
 \chi_i=\sg\big([p_i^{(0)}E;p_i^{(0)}S]\big)\in\R^{d_e+d_s},
\end{equation}
where $\sg$ blocks gradients through the first-pass prediction while keeping the second pass differentiable with respect to both $E$ and the noise endpoints. Remaining sequences use $\chi_i=0$ with a single denoiser pass.

\subsubsection{Asymmetric supervision of the channel table and predictor}

Because $\Lnelbo$ applies token cross-entropy directly only at $\gmin$, we introduce an auxiliary cross-entropy objective across the entire denoising path. We weight noise intervals equally per unit signal displacement measured in noise standard deviations: for fixed $(X,\boldsymbol{\varepsilon})$, the interpolation $\mathbf{y}_a=a\mathbf{x}+\boldsymbol{\varepsilon}$ moves at constant speed $\|\mathbf{x}\|_F=\sqrt{Ld_e}$, so averaging over normalized arc length reduces to uniform integration over $a$ (\hyperref[app:path]{Appendix D.1}). Setting $a_{\min}=e^{-\gmax/2}$, $a_{\max}=e^{-\gmin/2}$, $A=a_{\max}-a_{\min}$, and $\tau=(a-a_{\min})/A$, with change-of-variables Jacobian $\rho(\gamma)=|d\tau/d\gamma|=a/(2A)$, we define
\begin{equation}\label{df:20}
 \Laux=\frac{1}{A}\int_{a_{\min}}^{a_{\max}} C(-2\log a)\,da
 =\int_{\gmin}^{\gmax}\rho(\gamma) C(\gamma)\,d\gamma .
\end{equation}
This uniform integral in $a$ fixes the target weighting in the objective, while the sampling frequency of each interval is learned separately by the noise schedule.

DecoDLM applies asymmetric gradient routing across the two objectives: $\Lnelbo$ updates both the channel table $E$ and the predictor $\phi=(\theta,S,b)$, whereas $\Laux$ updates only $\phi$ by stopping its gradients into $E$ through both $\mathbf{z}_\gamma$ and $g_i$. This allows $S$ to learn predictive output features across all noise levels without distorting the channel geometry of $E$. Denoting partial derivatives with the first-pass self-conditioning input held fixed by $\partial^{\rm sg}$ and letting $\lambda>0$ weight the auxiliary term, we obtain
\begin{equation}\label{df:21}
 \boxed{G_{\tilde E}=\partial_{\tilde E}^{\rm sg}\Lnelbo,\qquad
 G_\phi=\partial_\phi^{\rm sg}\Lnelbo+\lambda\partial_\phi^{\rm sg}\Laux .}
\end{equation}
\hyperref[app:channel]{Appendices B.1} and \hyperref[app:context]{B.2} derive the resulting gradients for $E$ and $(S,b)$.

\subsection{Minimax second-moment scheduling for joint supervision}\label{sec:schedule}
Each training batch is partitioned into a reconstruction group evaluated at $\gmin$ and a diffusion group in which every sequence draws a single noise level shared by two coupled tasks: estimating the SNR-weighted diffusion integral in $\Lnelbo$, and computing the joint diffusion-plus-auxiliary gradient on the predictor (\hyperref[app:batch]{Appendix D.4}). DecoDLM learns the noise endpoints $(\gmin,\gmax)$ through $\Lnelbo$ and adapts the interior sampling density via a scale-invariant minimax criterion that bounds estimator variance for both tasks simultaneously.

\subsubsection{Noise range and sampling distribution}
Under \eqref{df:1}, the noisy observation means of tokens $v$ and $w$ are separated by $a\|e_v-e_w\|_2$ noise standard deviations: $E$ sets relative distances while $(\gmin,\gmax)$ set the global signal-to-noise range $[a_{\min},a_{\max}]$. Using $a=a_{\min}+A\tau$ from \eqref{df:20}, we transform uniform schedule time $t\sim\mathrm{Unif}(0,1)$ to $\tau\in[0,1]$ via a strictly monotone quantile map $Q_\psi$ constructed from $F_\psi$ with $F_\psi'>0$~\citep{vdm,replaid}:
\begin{equation}\label{df:23}
 \tau=Q_\psi(t)=\frac{F_\psi(t)-F_\psi(0)}{F_\psi(1)-F_\psi(0)},\quad
 j=Q_\psi'(t),\quad \gamma(t)=-2\log(a_{\min}+A\tau).
\end{equation}
As $t$ runs from $0$ to $1$, $\gamma(t)$ decreases monotonically from $\gmax$ to $\gmin$. Updating $(\gmin,\gmax)$ via $\Lnelbo$ shifts interior noise levels through $a=(1-\tau)a_{\min}+\tau a_{\max}$ (\hyperref[app:path]{Appendix D.1}), whereas at fixed endpoints $\psi$ induces the path density $r(\tau)=dt/d\tau=1/j$.

With $\rho(\gamma)=|d\tau/d\gamma|=a/(2A)$, the induced density on $\gamma$ is $w(\gamma)=r(\tau)\rho(\gamma)$. Dividing the integrands in \eqref{df:12} and \eqref{df:20} by $w(\gamma)$ with $r(\tau)=1/j$ and $e^{-\gamma}=a^2$ yields single-sequence unbiased estimators $jd_\tau$ and $jc_\tau$ sharing the same importance weight $j$, where
\begin{equation}\label{df:24}
 d_{\tau}=\frac{Aa}{L}\|\mathbf{x}-pE\|_F^2,\qquad
 c_{\tau}=-\frac1L\sum_{i=1}^L\log p_i(X_i).
\end{equation}
Thus $\E[jd_\tau]=\int_{\gmin}^{\gmax}D(\gamma)\,d\gamma$ and $\E[jc_\tau]=\Laux$, so varying $r(\tau)$ at fixed parameters and endpoints alters estimator variance without biasing either objective.

\subsubsection{Minimax sampling criterion and online learning}
Scheduling solely by the diffusion loss $d_\tau$ ignores how auxiliary cross-entropy shapes predictor updates across noise levels. To capture the combined supervision signal efficiently, we monitor the unweighted joint classifier gradient on the shared token classifier $(S,b)$ for one diffusion sequence, $G_\tau=\partial^{\rm sg}_{S,b}(d_\tau+\lambda c_\tau)$. Because contextual logits are linear in $(S,b)$ with $\chi$ held fixed, $\|G_\tau\|_F^2$ can be evaluated analytically from $L\times L$ Gram matrices without materializing per-example parameter tensors (\hyperref[app:gram]{Appendix B.3}).

Define the conditional second moments $B_d(\tau)=\E[d_\tau^2\mid\tau]$ and $B_g(\tau)=\E[\|G_\tau\|_F^2\mid\tau]$. Since importance weighting leaves $\E_r[jd_\tau]$ and $\E_r[jG_\tau]$ invariant, single-draw variances are governed by the unconditional second moments $M_k(r)=\int_0^1 B_k(\tau)/r(\tau)\,d\tau$ for $k\in\{d,g\}$ (\hyperref[app:opt]{Appendix D.2}). To put both tasks on a common dimensionless scale, we normalize each second moment by its uniform-sampling baseline $M_k(1)=\int_0^1 B_k(\tau)\,d\tau$ and minimize the larger relative second moment:
\begin{equation}\label{df:25}
 \min_{r>0,\,\int_0^1 r(\tau)\,d\tau=1}\ \max_{k\in\{g,d\}}\frac{M_k(r)}{M_k(1)} .
\end{equation}
For fixed parameters, fixed endpoints, and continuous positive $B_g,B_d$, \hyperref[app:opt]{Appendix D.2} shows that the unique minimizer over all positive densities takes the closed form
\[
 r_{\xi^*}(\tau)\ \propto\ \sqrt{\xi^*\,\frac{B_g(\tau)}{M_g(1)}+(1-\xi^*)\frac{B_d(\tau)}{M_d(1)}}
\]
for an optimal dual weight $\xi^*\in[0,1]$. Because uniform sampling $r\equiv 1$ is feasible, both relative second moments at the optimum are at most $1$; moreover, whenever $\xi^*\in(0,1)$, the two relative second moments are equalized: $M_g(r_{\xi^*})/M_g(1)=M_d(r_{\xi^*})/M_d(1)$.

Since the model and endpoints evolve throughout training, we approximate \eqref{df:25} online within the parametric family $r_\psi$ induced by $Q_\psi$. Reusing the stratified diffusion-group draws, each schedule update shifts the dual weight $\xi$ toward whichever relative second moment is larger while holding $\lambda$ fixed, and updates $\psi$ by descent on the resulting $\xi$-weighted objective (\hyperref[app:online]{Appendix D.3}).

\subsubsection{From the training density to the generation grid}
To align discretization resolution during sampling with the learned training density, we partition schedule time $[0,1]$ into $N$ equal intervals ($N+1$ grid nodes) and map the endpoints through $Q_\psi$~\citep{langflow,replaid}:
\begin{equation}\label{df:28}
 \tau_k=Q_\psi(k/N),\qquad a_k=a_{\min}+A\tau_k,\qquad
 \gamma_k=\gamma(k/N)=-2\log a_k,\qquad k=0,\ldots,N .
\end{equation}
Because $r(\tau)\,d\tau=dt$, every generation interval carries equal training probability mass $\int_{\tau_k}^{\tau_{k+1}}r(\tau)\,d\tau=1/N$. Writing $\bar r_k$ for the mean density on $[\tau_k,\tau_{k+1}]$, the step size satisfies $\Delta a_k=a_{k+1}-a_k=A/(N\bar r_k)$, placing finer discretization steps where training density is higher.

\begin{figure}[!t]
\centering
\definecolor{dfInk}{HTML}{1F2933}%
\definecolor{dfSlate}{HTML}{64748B}%
\definecolor{dfRule}{HTML}{CBD5E1}%
\definecolor{dfBg}{HTML}{F8F9FB}%
\definecolor{dfBlue}{HTML}{1B5E8A}%
\definecolor{dfBlueTint}{HTML}{EDF4F8}%
\definecolor{dfTerra}{HTML}{C44E2D}%
\definecolor{dfTerraTint}{HTML}{FDF1ED}%
\begin{tikzpicture}[font=\sffamily\fontsize{8.6}{10}\selectfont,text=dfInk,
  line width=.65pt,>={Stealth[length=4.2pt,width=3.2pt]},
  box/.style={draw=dfInk!45,fill=white,rounded corners=1.6pt,inner sep=3pt,align=center},
  ebox/.style={draw=dfBlue!80,fill=dfBlueTint,rounded corners=1.6pt,inner sep=3pt,align=center},
  sbox/.style={draw=dfTerra!80,fill=dfTerraTint,rounded corners=1.6pt,inner sep=3pt,align=center},
  sec/.style={anchor=west,text=dfInk,font=\sffamily\fontsize{8.6}{10}\selectfont\bfseries,inner sep=0pt},
  flow/.style={->,draw=dfInk,rounded corners=2pt,line width=.88pt},
  eflow/.style={->,draw=dfBlue,rounded corners=2pt,line width=.92pt},
  sflow/.style={->,draw=dfTerra,rounded corners=2pt,line width=.92pt},
  carry/.style={->,draw=dfInk!72,densely dashed,rounded corners=2pt,line width=.85pt},
  lbl/.style={font=\sffamily\fontsize{7.4}{8.5}\selectfont,text=dfSlate,inner sep=1.2pt,align=center},
  grp/.style={fill=dfBg,draw=dfRule,rounded corners=3pt,line width=.55pt}]
% ---- Top panel: Exact equal-area schematic density r(tau) in neutral Charcoal/Slate ----
\draw[grp] (0,6.28) rectangle (16.32,9.02);
\node[sec] at (.28,8.68) {Quantile-mapped generation grid (schematic)};
\node[lbl,anchor=east] at (16.04,8.68) {Equal training mass $\int_{\tau_k}^{\tau_{k+1}} r(\tau)\,d\tau = 1/N$,\quad $a = a_{\min} + A\tau$};
% Smooth schematic density r(tau) with mathematically exact equal-area deciles over [2.10, 15.60]
\def\densy#1{6.94 + 1.18*exp(-((#1-8.65)/3.45)^2) + 0.18}
\begin{scope}
  \clip (2.10,6.94) rectangle (15.60,8.46);
  \fill[dfSlate!12] (2.10,6.94)
    -- plot[domain=2.10:15.60,samples=80] (\x, {\densy{\x}})
    -- (15.60,6.94) -- cycle;
  % Highlight one exact equal-area interval [tau_k, tau_{k+1}] = [7.97, 8.68] (area = 1/10)
  \fill[dfInk!22] (7.97,6.94)
    -- plot[domain=7.97:8.68,samples=20] (\x, {\densy{\x}})
    -- (8.68,6.94) -- cycle;
  % Exact equal-area decile partitions (each slice has identical geometric area 1/10)
  \foreach \xq in {4.97,6.28,7.20,7.97,8.68,9.40,10.18,11.12,12.50}{
    \draw[dfSlate!55,line width=.48pt] (\xq,6.94)--(\xq,{\densy{\xq}});}
  \draw[dfInk,line width=1.15pt] plot[domain=2.10:15.60,samples=80] (\x, {\densy{\x}});
\end{scope}
\draw[dfInk!75,line width=.7pt] (2.10,6.94)--(15.60,6.94);
\foreach \xq in {2.10,4.97,6.28,7.20,7.97,8.68,9.40,10.18,11.12,12.50,15.60}{
  \filldraw[fill=white,draw=dfInk!80,line width=.6pt] (\xq,6.94) circle (1.45pt);}
\fill[dfInk] (7.97,6.94) circle (1.95pt);
\fill[dfInk] (8.68,6.94) circle (1.95pt);
\node[lbl,anchor=east,text=dfInk] at (1.95,7.62) {$r(\tau)$};
\node[lbl,anchor=east] at (1.95,6.94) {Coord.\ $\tau$};
\node[lbl,anchor=west] at (2.00,6.56) {$0\;(a_{\min},\,\gmax)$};
\node[lbl,anchor=east] at (15.72,6.56) {$1\;(a_{\max},\,\gmin)$};
\node[lbl,text=dfInk] at (7.86,6.56) {$\tau_k$};
\node[lbl,text=dfInk] at (8.78,6.56) {$\tau_{k+1}$};
\draw[dfInk!75,line width=.55pt,->] (11.00,8.12)--(8.76,7.92);
\node[lbl,text=dfInk,anchor=west] at (11.06,8.12) {higher $r(\tau)\Rightarrow$ finer $\Delta a_k = A/(N\bar r_k)$};
% ---- Bottom panel: Single-step transition Node k -> Node k+1 ----
\draw[grp] (0,.44) rectangle (2.98,5.96);
\draw[grp] (13.34,.44) rectangle (16.32,5.96);
\draw[grp] (3.52,2.76) rectangle (12.80,5.96);
\draw[grp] (3.52,.44) rectangle (12.80,2.50);
\node[sec] at (.26,5.64) {Node $k$};
\node[sec] at (13.60,5.64) {Node $k{+}1$};
\node[sec,text=dfBlue] at (3.78,5.64) {Continuous state update (Euler)};
\node[lbl,anchor=east] at (12.54,5.64) {$\Delta a_k = a_{k+1}-a_k$};
\node[sec] at (3.78,2.18) {Self-conditioning};
\foreach \xx/\kk/\tag in {1.49/k/L,14.83/{k+1}/R}{
 \node[ebox,minimum width=19.5mm,minimum height=7.8mm] (z\tag) at (\xx,4.86) {$\mathbf z^{[\kk]}$};
 \node[box,minimum width=19.5mm,minimum height=7.8mm] (c\tag) at (\xx,1.22) {$\chi^{[\kk]}$};
 \foreach \off in {.09,.045,0}{
  \draw[draw=dfInk!55,rounded corners=1.6pt,fill=white] (\xx-1.02+\off,2.28+\off) rectangle (\xx+1.02+\off,3.96+\off);}
 \node[align=center,font=\sffamily\fontsize{8.2}{9.4}\selectfont] (d\tag) at (\xx,3.50) {Denoiser\\$\gamma_{\kk}$};
 \draw[dfRule,line width=.5pt] (\xx-.84,3.06)--(\xx+.84,3.06);
 \node[font=\sffamily\fontsize{8.4}{9.4}\selectfont] at (\xx,2.66) {$p^{[\kk]}$};
 \draw[eflow] (z\tag.south)--(\xx,4.05);
 \draw[carry] (c\tag.north)--(\xx,2.28);}
% State update in normalized coordinates y_a = z / sigma
\node[box,minimum width=21.5mm,minimum height=8.4mm] (div) at (5.16,4.86) {$\div\,\sigma_{\gamma_k}$};
\node[box,minimum width=21.5mm,minimum height=8.4mm] (mul) at (11.16,4.86) {$\times\,\sigma_{\gamma_{k+1}}$};
\node[circle,draw=dfBlue,fill=dfBlueTint,inner sep=1.7pt,line width=.8pt] (sum) at (8.16,4.86) {$+$};
\draw[eflow] (zL.east)--(div.west);
\draw[eflow] (div.east)--node[above,lbl,text=dfBlue] {$\mathbf y^{[k]}$} (sum.west);
\draw[eflow] (sum.east)--node[above,lbl,text=dfBlue] {$\mathbf y^{[k+1]}$} (mul.west);
\draw[eflow] (mul.east)--(zR.west);
\node[ebox,minimum width=23.5mm,minimum height=9.0mm] (em) at (5.16,3.42) {Channel mean\\[-1pt]$p^{[k]}E$};
\node[box,minimum width=17.5mm,minimum height=8.2mm] (stp) at (8.16,3.42) {$\times\,\Delta a_k$};
\node[sbox,minimum width=23.5mm,minimum height=9.0mm] (sm) at (5.16,1.22) {Output mean\\[-1pt]$p^{[k]}S$};
\node[box,minimum width=44mm,minimum height=9.6mm] (cat) at (9.96,1.22) {};
\node[font=\sffamily\fontsize{8.1}{9}\selectfont] at (9.96,1.42) {Concatenate $[\textcolor{dfBlue}{p^{[k]}E};\textcolor{dfTerra}{p^{[k]}S}]$};
\foreach \q/\sh in {0/32,1/78,2/52}{\fill[dfBlue!\sh] (9.12+.15*\q,.86) rectangle ++(.125,.20);}
\foreach \q/\sh in {0/28,1/66,2/42,3/84,4/52,5/72,6/36}{\fill[dfTerra!\sh] (9.60+.15*\q,.86) rectangle ++(.125,.20);}
\draw[dfInk,line width=.88pt] (2.51,2.66)--(3.26,2.66);
\fill[dfInk] (3.26,2.66) circle (1.5pt);
\draw[eflow] (3.26,2.66)|-(em.west);
\draw[sflow] (3.26,2.66)|-(sm.west);
\draw[eflow] (em.east)--(stp.west);
\fill[dfBlue] (6.80,3.42) circle (1.5pt);
\draw[eflow] (stp.north)--(sum.south);
\node[lbl,text=dfBlue,anchor=west] at (9.26,3.42) {Euler increment $\Delta a_k\,p^{[k]}E$};
\draw[eflow] (6.80,3.42)|-([yshift=1.8mm]cat.west);
\draw[sflow] (sm.east)--(7.12,1.22)|-([yshift=-1.8mm]cat.west);
\draw[carry] (cat.east)--(cR.west);
% Clean lifecycle footer aligned with Eq. (17)
\node[font=\sffamily\fontsize{7.2}{8.4}\selectfont,text=dfSlate] at (8.16,.14)
 {Init ($k{=}0$): $\mathbf{z}^{[0]}\sim\N(0,I),\;\chi^{[0]}=0$\qquad$|$\qquad Terminal ($k{=}N,\,\gamma_N=\gmin$): greedy decoding from $p^{[N]}$};
\end{tikzpicture}
\caption{One generation step on the learned quantile grid. \textbf{Top:} Equal-area partitions ($\int_{\tau_k}^{\tau_{k+1}} r(\tau)\,d\tau=1/N$) under the learned minimax density $r(\tau)$ (shown in black and gray to reflect joint scheduling) induce $N$ discretization steps of size $\Delta a_k=A/(N\bar r_k)$ via $a=a_{\min}+A\tau$, placing finer steps where $r(\tau)$ is higher (empirical curves appear in Section~\ref{sec:schedule-results}). \textbf{Bottom:} Across one step $[k,k+1]$ of \eqref{df:29}, both nodes invoke the denoiser of Figure~\ref{fig:architecture}, totaling $N+1$ NFEs with the terminal greedy readout at $k=N$. The expected channel embedding $p^{[k]}E$ (\textcolor{dfBlue}{blue}) drives the Euler state update in normalized coordinates $\mathbf{y}_a$, while $[p^{[k]}E;p^{[k]}S]$ (\textcolor{dfBlue}{blue} $+$ \textcolor{dfTerra}{red}) forms the self-conditioning input $\chi^{[k+1]}$ at the next node.}\label{fig:flow}
\end{figure}
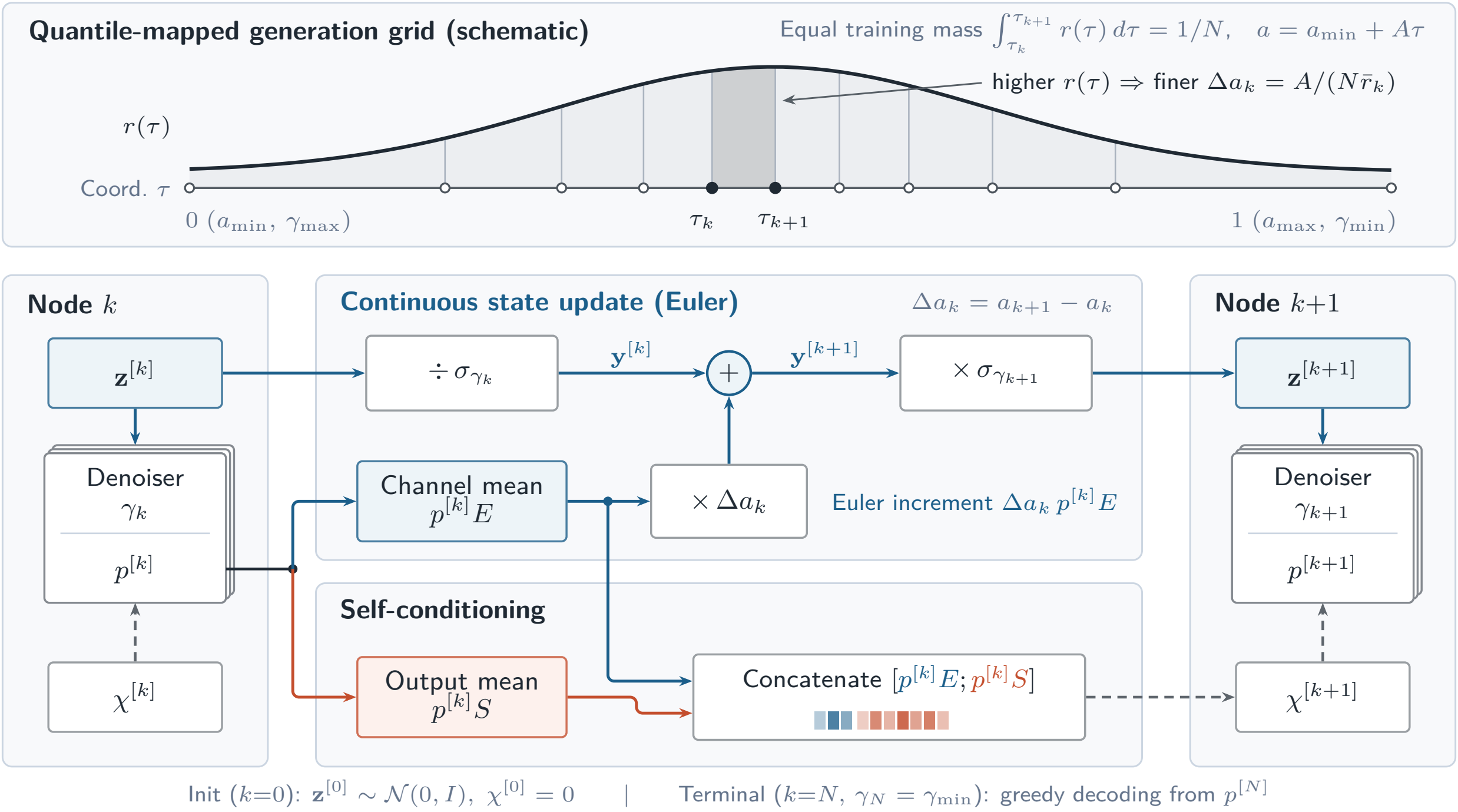

Sampling initializes $\mathbf{z}^{[0]}\sim\N(0,I)$ and $\chi^{[0]}=0$. Across each discretization step $k\in\{0,\ldots,N-1\}$, the denoiser outputs $p^{[k]}$ via \eqref{df:3}, advances the normalized state $\mathbf{y}_a=\mathbf{z}_\gamma/\sigma_\gamma$ by an Euler update with velocity $p^{[k]}E$ from \eqref{df:17}, rescales back to $\mathbf{z}^{[k+1]}$, and carries the concatenated expected embeddings forward as the next self-conditioning input (Figure~\ref{fig:flow}):
\begin{equation}\label{df:29}\begin{aligned}
 \mathbf{y}^{[k+1]}&=\mathbf{z}^{[k]}/\sigma_{\gamma_k}+(a_{k+1}-a_k)p^{[k]}E,\\
 \mathbf{z}^{[k+1]}&=\sigma_{\gamma_{k+1}}\mathbf{y}^{[k+1]},\quad \chi^{[k+1]}=[p^{[k]}E;p^{[k]}S].\end{aligned}
\end{equation}
At the terminal node $\gamma_N=\gmin$, one final denoiser pass produces $p^{[N]}$ for greedy token decoding. Consequently, $N$ discretization steps require $N+1$ denoiser function evaluations (NFEs) in total.
\section{Experiments}\label{sec:experiments}
We evaluate DecoDLM on the One Billion Word benchmark (LM1B)~\citep{lm1b} in terms of held-out likelihood bounds, unconditional generation quality under fixed sampling budgets, learned schedule geometry, and the structural divergence between the channel and output embedding tables.

\subsection{Experimental setup}\label{sec:setup}
\paragraph{Dataset.}
Following LangFlow~\citep{langflow}, we tokenize LM1B with the 30,522-token uncased BERT WordPiece vocabulary~\citep{bert} and pack sentences into fixed-length sequences of $L=128$ tokens, yielding 7,016,956 training sequences, 70,879 validation sequences held out at a sentence boundary prior to shuffling, and 71,824 test sequences. Full preprocessing and batching details are provided in \hyperref[app:exp-data]{Appendix E.1}.

\paragraph{Model and training.}
The denoiser employs a 12-layer diffusion Transformer backbone~\citep{peebles2023dit} of width $d_s=768$ with 12 attention heads, rotary position embeddings~\citep{roformer}, AdaLN-Zero modulation, and dropout rate $0.1$, totaling 113.3M trainable denoiser parameters plus 74 schedule parameters. The channel embedding table uses $d_e=16$ with $\|e_v\|_2=4$ and the output embedding table uses $d_s=768$, giving a concatenated dual-table self-conditioning dimension of $d_e+d_s=784$. We train from scratch for $10^6$ steps with seed 1, global batch size 512, auxiliary weight $\lambda=1$, and self-conditioning fraction $1/4$, using AdamW~\citep{adamw} with RePlaid's two-group learning rates ($10^{-2}$ for $\tilde E$ and $3\times 10^{-4}$ for $\phi$)~\citep{replaid}, online minimax scheduling, and exponential moving averages (EMA) for evaluation. Full architecture, initialization, mixed-precision, and optimization specifications appear in \hyperref[app:exp-train]{Appendix E.2} and Table~\ref{tab:hyperparams}.

\paragraph{Baselines and evaluation protocol.}
We compare DecoDLM against autoregressive and diffusion language models evaluated under the aligned 0.1B-parameter, $10^6$-step LM1B benchmark of \citet{langflow} using $L=128$, uncased BERT WordPiece, batch size 512, \texttt{lm1b-wrap} packing, the shared test split, and FP32 GPT-2 Large GenPPL scoring: an autoregressive Transformer~\citep{langflow}; absorbing discrete diffusion models D3PM Absorb~\citep{d3pm}, DiffusionBERT~\citep{diffusionbert}, SEDD Absorb~\citep{sedd}, and MDLM~\citep{mdlm}; uniform discrete diffusion models D3PM Uniform~\citep{d3pm}, SEDD Uniform~\citep{sedd}, UDLM~\citep{udlm}, and Duo~\citep{duo}; and continuous diffusion models Diffusion-LM~\citep{diffusionlm}, FLM~\citep{flm}, Plaid~\citep{plaid}, and LangFlow~\citep{langflow}. Baseline numbers in Table~\ref{tab:main-results} follow \citet{langflow}.

For DecoDLM, we select the checkpoint with the lowest full-validation NELBO evaluated every 1,250 steps, which occurs at step $10^6$. We report two valid full-test likelihood upper bounds: the continuous-time variational NELBO using exact low-endpoint reconstruction, same-time self-conditioning, and 16-row stratification, and the attached probability-flow ODE bound integrated with 128 second-order Heun steps (\hyperref[app:ode]{Appendix C}), which differentiates through both expected embeddings in $\chi$.

For unconditional generation, we sample 1,024 sequences of length 128 with seed 1. Across all samplers, $N$ discretization steps followed by one terminal greedy readout pass at $\gmin$ require $N+1$ denoiser evaluations (NFEs). Following \citet{langflow}, at a given sampling budget (128 by default, and 16 to 256 in our scaling study), deterministic Euler ODE uses one fewer transition so that total NFEs equal the budget (127 steps and 128 NFEs at budget 128), whereas both stochastic samplers---DDPM ancestral sampling~\citep{langflow,plaid} (denoted SDE-DDPM) and re-noising \texttt{elf} SDE sampling (denoted SDE-ELF) with $\Delta\gamma=0.1$, both at temperature $T=0.9$---perform transitions equal to the budget plus the terminal readout (128 steps and 129 NFEs at budget 128). Unless stated otherwise, main results use the default budget of 128. For metrics not reported in \citet{langflow}---specifically LangFlow's SDE unigram entropy in Table~\ref{tab:main-results}, multi-budget scaling, temperature-sweep frontiers, SDE-ELF sampling, and lexical diversity diagnostics (Section~\ref{sec:nfe-results} and \hyperref[app:qualitative]{Appendix F})---we evaluate the official released LangFlow LM1B checkpoint under the identical seed-1 scoring pipeline. Generation quality is measured by FP32 GPT-2 Large generative perplexity (GenPPL)~\citep{gpttwo} under LangFlow's retokenization protocol, together with mean per-sequence BERT unigram entropy in nats and $n$-gram diversity statistics (\hyperref[app:qualitative]{Appendix F}). Full evaluation specifications appear in \hyperref[app:exp-eval]{Appendix E.3}.

\subsection{Likelihood bounds and generation quality}\label{sec:main-results}
Table~\ref{tab:main-results} compares DecoDLM against autoregressive, discrete diffusion, and continuous diffusion baselines on LM1B at $10^6$ training steps. At step $10^6$, DecoDLM achieves a full-validation NELBO of $3.617$ nats/token ($37.23$ PPL), decomposing into $0.904$ nats reconstruction, $2.713$ nats diffusion, and a negligible prior term of $3.5\times 10^{-15}$ nats. On the full test split, DecoDLM attains $3.620$ nats/token ($37.34$ PPL), a generalization gap of $0.11$ PPL, and an attached probability-flow ODE likelihood bound of $3.681$ nats/token ($39.70$ PPL).

\paragraph{Unconditional generation.}
At the default budget of 128, deterministic Euler ODE sampling with our 113.3M-parameter DecoDLM reaches $78.26$ GenPPL with $4.302$ nats unigram entropy, close to the LM1B data entropy of $4.32$ nats~\citep{langflow}. Compared with 130M-parameter LangFlow ODE ($92.3$ GenPPL), this reduces GenPPL by $14.0$ points ($15.2\%$). It also yields lower GenPPL than the discrete diffusion baselines (Duo $97.6$, UDLM $99.8$, MDLM $103.9$, SEDD Absorb $115.9$) and 1,024-step FLM ($96.9$), and is comparable to Plaid ($77.3$) while avoiding Plaid's severe embedding collapse (Section~\ref{sec:embedding-results}). Under stochastic sampling at $T=0.9$, re-noising \texttt{elf} SDE lowers GenPPL to $64.51$ versus $74.05$ for LangFlow under the same sampler ($-12.9\%$), while DDPM ancestral sampling reaches $55.28$ GenPPL---the lowest GenPPL among the models in Table~\ref{tab:main-results}, $4.1$ points ($6.9\%$) below LangFlow SDE ($59.4$) and $11.4$ points ($17.1\%$) below the 130M autoregressive Transformer ($66.7$). Note, however, that the autoregressive Transformer retains a substantially stronger test perplexity ($22.8$ vs.\ $37.34$), and lower-temperature SDE sampling trades a modest reduction in unigram entropy ($4.228$ vs.\ $4.32$ nats) while preserving high $n$-gram diversity ($0.984$ Distinct-2, $0.07\%$ repeated 4-grams, and $0\%$ duplicate samples; Table~\ref{tab:diversity} in \hyperref[app:qualitative]{Appendix F}).

\paragraph{Likelihood upper bounds.}
DecoDLM achieves lower perplexity upper bounds than LangFlow under both evaluation methods: its continuous-time NELBO ($37.34$ PPL) is $6.9$ PPL lower than LangFlow's SDE bound ($44.2$), and its attached chain-rule ODE bound ($39.70$ PPL) is $5.6$ PPL lower than LangFlow's chain-rule ODE bound ($45.3$), while also yielding lower bounds than SEDD Uniform ($40.3$), DiffusionBERT ($63.8$), D3PM Absorb ($76.9$), Diffusion-LM ($118.6$), and D3PM Uniform ($137.9$). Consistent with \citet{replaid}, DecoDLM's single-sample attached ODE bound sits above its continuous-time NELBO; because omitting the chain-rule self-conditioning derivative in the ODE divergence estimator underestimates perplexity~\citep{replaid}, Table~\ref{tab:main-results} compares valid variational and chain-rule bounds while noting LangFlow's detached ODE figure ($30.0$) in the caption. Pure likelihood-trained models without auxiliary cross-entropy---MDLM ($31.0$), SEDD Absorb ($32.0$), Plaid ($32.4$), Duo ($33.6$), and UDLM ($33.8$)---achieve lower variational perplexity upper bounds, though they exhibit higher GenPPL (or severe embedding collapse in Plaid).

\begin{table}[!htbp]
\centering
\footnotesize
\setlength{\tabcolsep}{3.8pt}
\caption{LM1B comparison at $10^6$ training steps under the aligned LangFlow evaluation protocol ($L=128$, uncased BERT WordPiece, batch size 512)~\citep{langflow}. All diffusion Test PPL values are valid upper bounds (for DecoDLM, ODE reports the 128-Heun-step attached chain-rule ODE bound and SDE reports the continuous-time NELBO bound); GenPPL is scored by FP32 GPT-2 Large on 1,024 samples at the default budget of 128 (Section~\ref{sec:setup}) unless noted (LM1B data and AR entropy: $4.32$ nats). Superscripts: $^{\dagger}$1M-step baselines retrained under \texttt{lm1b-wrap} in \citet{langflow}; $^{\S}$prior published baselines compiled in \citet{langflow} (SEDD Uniform without packing); $^{\ddagger}$evaluated from the official released LangFlow LM1B checkpoint under the shared protocol. For LangFlow ODE, we report the valid chain-rule bound ($45.3$; omitting the chain-rule derivative yields $30.0$~\citep{langflow,replaid}).}\label{tab:main-results}
\begin{tabular}{@{}llcccc@{}}
\toprule
Category & Model & Params & Test PPL $\downarrow$ & GenPPL $\downarrow$ & Entropy (nats)\\\midrule
Autoregressive & Transformer$^{\dagger}$ & 130M & 22.8 & 66.7 & 4.32\\\midrule
\multirow{4}{*}{\shortstack[l]{Discrete Diffusion\\(Absorbing)}}
 & D3PM Absorb$^{\S}$ & 130M & 76.9 & -- & --\\
 & DiffusionBERT$^{\S}$ & 130M & 63.8 & -- & --\\
 & SEDD Absorb$^{\dagger}$ & 130M & 32.0 & 115.9 & --\\
 & MDLM$^{\dagger}$ & 130M & \textbf{31.0} & 103.9 & --\\\midrule
\multirow{4}{*}{\shortstack[l]{Discrete Diffusion\\(Uniform)}}
 & D3PM Uniform$^{\S}$ & 130M & 137.9 & -- & --\\
 & SEDD Uniform$^{\S}$ & 130M & 40.3 & -- & --\\
 & UDLM$^{\dagger}$ & 130M & 33.8 & 99.8 & --\\
 & Duo$^{\dagger}$ & 130M & 33.6 & 97.6 & --\\\midrule
\multirow{8}{*}{\shortstack[l]{Continuous\\Diffusion}}
 & Diffusion-LM$^{\S}$ & -- & 118.6 & -- & --\\
 & FLM (1,024 steps)$^{\S}$ & -- & -- & 96.9 & --\\
 & Plaid$^{\dagger}$ & 108M & 32.4 & 77.3 & --\\
 & LangFlow (ODE, w/ chain rule)$^{\dagger}$ & 130M & 45.3 & 92.3 & 4.31\\
 & LangFlow (SDE, $T{=}0.9$)$^{\dagger}$ & 130M & 44.2 & 59.4 & 4.254$^{\ddagger}$\\\cmidrule(l){2-6}
 & \textbf{DecoDLM (ODE, w/ chain rule, $T{=}1.0$)} & 113.3M & 39.70 & 78.26 & 4.302\\
 & \textbf{DecoDLM (SDE-ELF, $T{=}0.9$)} & 113.3M & 37.34 & 64.51 & 4.221\\
 & \textbf{DecoDLM (SDE-DDPM, $T{=}0.9$)} & 113.3M & 37.34 & \textbf{55.28} & 4.228\\\bottomrule
\end{tabular}
\end{table}

\begin{figure}[!htbp]
\centering
\includegraphics[width=\textwidth]{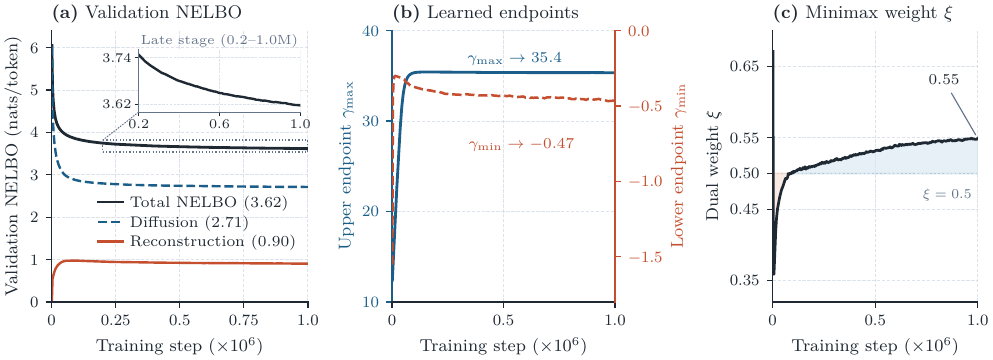}
\caption{LM1B training dynamics over $10^6$ steps (complete 800-point EMA validation trajectory evaluated every 1,250 steps). \textbf{(a)} Validation NELBO decomposes into diffusion and reconstruction terms, following an overall downward trend to $3.62$ nats/token ($37.23$ PPL); the inset magnifies late-stage progression over $0.2$--$1.0\times 10^6$ steps. \textbf{(b)} Evolution of both learned EMA endpoints: $\gmax$ (left axis) rises from $12.3$ to $35.4$, while $\gmin$ (right axis) rises early from $-1.61$ to $-0.30$ before settling near $-0.47$. \textbf{(c)} Minimax dual weight $\xi$ on the joint classifier gradient rises from $0.36$ to $0.55$, indicating sustained joint weighting across training.}\label{fig:curves}
\end{figure}

Figure~\ref{fig:curves} tracks validation NELBO decomposition and schedule dynamics over $10^6$ steps across all 800 validation evaluations, declining overall from $6.05$ nats at step 1,250. Early in training, the variational objective raises $\gmin$ from $-1.61$ to $-0.30$ and expands $\gmax$ from $12.3$ to $35.4$, pushing the low-endpoint reconstruction loss to a peak of $0.98$ nats near step 72.5k. Thereafter, both reconstruction and diffusion follow an overall downward trend with minor local fluctuations as $\gmin$ settles near $-0.47$, while the total validation NELBO continues to decline gradually from $3.75$ to $3.62$ nats over $0.2$--$1.0\times 10^6$ steps (inset of Figure~\ref{fig:curves}(a)). Concurrently, the minimax dual weight $\xi$ on the joint classifier gradient rises from $0.36$ at step 5k to $0.55$ at step $10^6$, indicating that both relative second moments remain active throughout training rather than collapsing onto a single criterion.

\subsection{Sampling efficiency and quality--diversity trade-off}\label{sec:nfe-results}
\begin{figure}[!t]
\centering
\includegraphics[width=\textwidth]{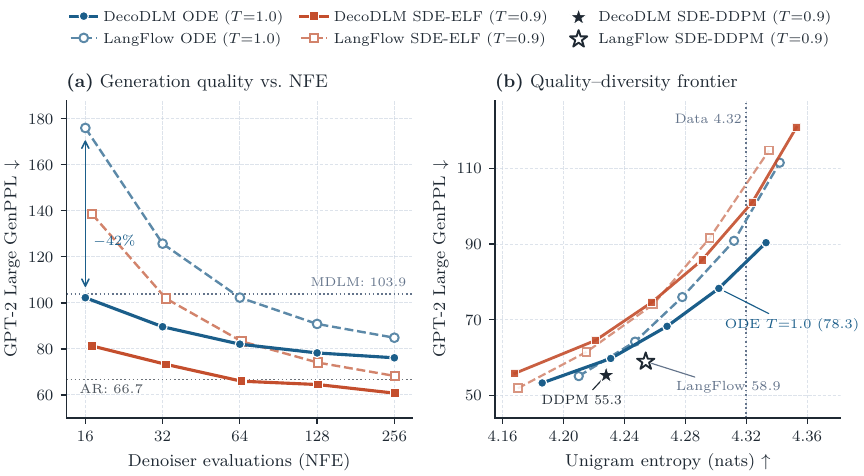}
\caption{Sampling efficiency and quality--diversity trade-off on LM1B (1,024 samples, shared seed-1 protocol; LangFlow evaluated from the official released checkpoint). \textbf{(a)} Fixed-temperature GenPPL versus denoiser evaluations (NFE) across budgets 16--256 (Section~\ref{sec:setup}); dotted lines mark Table~\ref{tab:main-results} reference values for MDLM (budget 128) and AR. DecoDLM achieves lower fixed-temperature GenPPL across all budgets, with the largest relative gains at budget 16 ($-41.9\%$ for ODE). \textbf{(b)} Temperature-sweep GenPPL--entropy trade-off at budget 128 (displaying points within $4.16$--$4.36$ nats): DecoDLM improves the ODE frontier in the mid-to-high entropy regime ($\ge 4.25$ nats) and the SDE-ELF frontier at high entropy ($\ge 4.29$ nats), while DDPM ancestral sampling (SDE-DDPM, $T=0.9$, stars) sits below both curves ($55.28$ at $4.228$ nats vs.\ $58.93$ at $4.254$ nats).}\label{fig:sampling-scaling}
\end{figure}

Table~\ref{tab:nfe-scaling} and Figure~\ref{fig:sampling-scaling} compare DecoDLM against the official released LangFlow LM1B checkpoint under the shared seed-1 evaluation pipeline across sampling budgets from 16 to 256 and temperature sweeps at the default budget of 128, following the ODE/SDE convention defined in Section~\ref{sec:setup}.

\paragraph{Few-step budget scaling.}
At fixed default temperatures ($T=1.0$ for ODE; $T=0.9$ for SDE-ELF), DecoDLM achieves lower GenPPL than LangFlow across all tested budgets---by $10.3\%$--$41.9\%$ under deterministic ODE sampling and by $11.0\%$--$41.4\%$ under re-noising \texttt{elf} SDE sampling. The relative margin is largest in the few-step regime: at budget 16, DecoDLM ODE reduces GenPPL from $176.00$ to $102.26$ ($-41.9\%$)---slightly below budget-128 MDLM ($103.9$)---while maintaining unigram entropy close to data ($4.295$ nats) and low 4-gram repetition ($0.004\%$). At intermediate budgets, budget-32 DecoDLM (ODE $89.63$, SDE-ELF $73.28$) slightly improves upon budget-128 LangFlow (ODE $90.85$, SDE-ELF $74.05$), and budget-64 DecoDLM ($82.05$ / $65.97$) improves upon budget-256 LangFlow ($84.86$ / $68.25$). The relative gap narrows as the budget increases ($10.3\%$--$11.0\%$ at budget 256), reflecting reduced discretization error at finer grids. Note that at fixed temperature $T$, the two models can operate at slightly different unigram entropies---particularly under SDE-ELF at $T=0.9$, where DecoDLM exhibits $0.03$--$0.08$ nats lower entropy than LangFlow---whereas deterministic ODE at $T=1.0$ stays close to data entropy for both models ($4.302$ vs.\ $4.312$ nats at budget 128). We therefore evaluate the GenPPL--entropy trade-off directly next.

\paragraph{Quality--diversity frontier.}
Figure~\ref{fig:sampling-scaling}(b) sweeps sampling temperature at budget 128 ($T\in\{0.85,0.90,0.95,1.00,1.05\}$ for ODE; $T\in\{0.80,\ldots,1.10\}$ for SDE-ELF, displaying points within $4.16$--$4.36$ nats). Along the deterministic ODE frontier, both models perform comparably at lower entropies ($4.21$--$4.24$ nats, with LangFlow slightly lower at $4.21$ nats), whereas DecoDLM achieves clearly lower GenPPL in the mid-to-high entropy regime ($\ge 4.25$ nats) near the LM1B data entropy ($4.32$ nats), lowering GenPPL by $13.9\%$--$19.0\%$ at $4.30$--$4.34$ nats ($78.26$ at $4.302$ and $90.36$ at $4.333$, vs.\ $90.85$ at $4.312$ and $111.51$ at $4.342$). Along the re-noising \texttt{elf} SDE frontier, LangFlow attains lower GenPPL at lower entropies ($\le 4.22$ nats), the two curves nearly coincide near $4.26$ nats ($74.59$ vs.\ $74.05$), and DecoDLM attains lower GenPPL at higher entropies ($\ge 4.29$ nats); consequently, the fixed-$T=0.9$ SDE-ELF gap at budget 128 in Table~\ref{tab:nfe-scaling} ($64.51$ vs.\ $74.05$) partly reflects DecoDLM operating at lower entropy ($4.221$ vs.\ $4.259$ nats). Under DDPM ancestral sampling at $T=0.9$ (stars), both models lie well below their respective ODE and SDE-ELF frontiers, with DecoDLM reaching $55.28$ GenPPL at $4.228$ nats versus $58.93$ at $4.254$ nats for LangFlow (a single-temperature operating point differing by $0.026$ nats in entropy).

\begin{table}[!htbp]
\centering
\footnotesize
\setlength{\tabcolsep}{5.2pt}
\caption{Generation quality across sampling budgets on LM1B (1,024 samples, seed 1, shared FP32 GPT-2 Large scoring pipeline; LangFlow evaluated from the official released checkpoint). Following Section~\ref{sec:setup}, ODE uses $\text{Budget}-1$ steps ($\text{Budget}$ NFEs) and SDE-ELF uses $\text{Budget}$ steps ($\text{Budget}+1$ NFEs).}\label{tab:nfe-scaling}
\begin{tabular}{@{}cccccccc@{}}
\toprule
\multirow{2}{*}{Budget} & \multicolumn{3}{c}{Deterministic ODE ($T{=}1.0$)} & & \multicolumn{3}{c}{Re-noising SDE-ELF ($T{=}0.9$)}\\
\cmidrule(lr){2-4}\cmidrule(lr){6-8}
 & \shortstack{LangFlow\\GenPPL / Ent.} & \shortstack{\textbf{DecoDLM}\\GenPPL / Ent.} & $\Delta$ & & \shortstack{LangFlow\\GenPPL / Ent.} & \shortstack{\textbf{DecoDLM}\\GenPPL / Ent.} & $\Delta$\\\midrule
16  & 176.00 / 4.351 & \textbf{102.26} / 4.295 & $-41.9\%$ & & 138.57 / 4.278 & \textbf{81.27} / 4.199 & $-41.4\%$\\
32  & 125.73 / 4.335 & \textbf{89.63} / 4.304  & $-28.7\%$ & & 101.88 / 4.269 & \textbf{73.28} / 4.215 & $-28.1\%$\\
64  & 102.30 / 4.319 & \textbf{82.05} / 4.302  & $-19.8\%$ & & 83.28 / 4.259  & \textbf{65.97} / 4.214 & $-20.8\%$\\
128 & 90.85 / 4.312  & \textbf{78.26} / 4.302  & $-13.9\%$ & & 74.05 / 4.259  & \textbf{64.51} / 4.221 & $-12.9\%$\\
256 & 84.86 / 4.306  & \textbf{76.14} / 4.300  & $-10.3\%$ & & 68.25 / 4.250  & \textbf{60.76} / 4.218 & $-11.0\%$\\\bottomrule
\end{tabular}
\end{table}

\subsection{Learned schedule geometry and second-moment balancing}\label{sec:schedule-results}
\begin{figure}[!t]
\centering
\includegraphics[width=\textwidth]{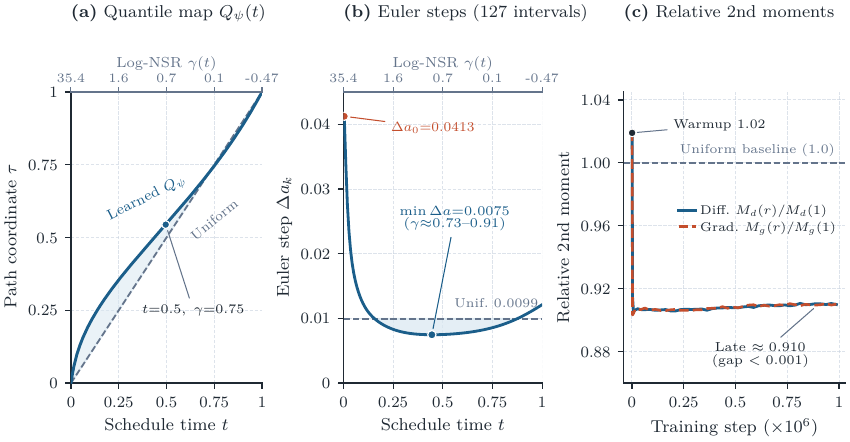}
\caption{Learned LM1B schedule geometry and empirical second-moment verification. \textbf{(a)} Step-$10^6$ EMA quantile map $\tau=Q_\psi(t)$ (top axis: log-NSR $\gamma(t)$) rises steeply near the prior and flattens across mid-noise relative to uniform $\tau=t$. \textbf{(b)} Induced Euler step sizes $\Delta a_k$ across the 127 intervals (128-node ODE grid); shaded region marks finer-than-uniform spacing ($\min \Delta a=0.0075$ near $\gamma\approx 0.73$--$0.91$). \textbf{(c)} Window-pooled online relative second moments $\widehat M_d(r)/\widehat M_d(1)$ (\textcolor{dfBlue}{blue}, diffusion) and $\widehat M_g(r)/\widehat M_g(1)$ (\textcolor{dfTerra}{red}, joint classifier gradient) estimated on the same stratified training diffusion batches across $10^6$ steps: from the 1,000-step warmup average ($1.02$), both drop simultaneously to $\approx 0.910$ ($-9\%$) and converge to nearly equal levels in late training (gap $<0.001$).}\label{fig:schedule-plot}
\end{figure}

Figure~\ref{fig:schedule-plot} examines the learned EMA schedule geometry at step $10^6$ ($j\in[0.75,4.39]$) together with online relative second moments logged throughout training. Relative to uniform sampling in $\tau$ (dashed diagonal in Figure~\ref{fig:schedule-plot}(a)), the learned quantile map $Q_\psi(t)$ rises steeply near the prior ($t\to 0$) and flattens across the mid-noise regime, concentrating training samples where token disambiguation and joint supervision variance are highest. On the resulting 128-node ODE grid (Figure~\ref{fig:schedule-plot}(b)), the step size $\Delta a_k$ contracts from $0.041$ across the initial high-noise step ($\gamma:35.4\to 6.4$) to a minimum of $0.0075$ around $t\approx 0.44$--$0.50$ ($\gamma\approx 0.73$--$0.91$), over $5.5\times$ finer than the initial step, before widening modestly to $0.012$ near $\gmin$.

To check whether the online minimax updates realize the second-moment behavior predicted in Section~\ref{sec:schedule} and \hyperref[app:opt]{Appendix D.2}, Figure~\ref{fig:schedule-plot}(c) plots the window-pooled relative second moments $\widehat M_d(r)/\widehat M_d(1)$ for the diffusion loss and $\widehat M_g(r)/\widehat M_g(1)$ for the joint classifier gradient across training. Here both $\widehat M_k(r)=\operatorname{mean}(j^2\widehat B_k)$ and the uniform baseline $\widehat M_k(1)=\operatorname{mean}(j\widehat B_k)$ are importance-weighted single-sequence estimates computed on the same stratified training diffusion batches (logged every 100 steps plus validation steps) and pooled over non-overlapping windows. Two empirical properties emerge:
\begin{enumerate}
\item \textbf{Simultaneous reduction below uniform sampling.} Over the 1,000-step warmup prior to the first curve update, both pooled ratios lie slightly above the uniform baseline ($1.02$ for both diffusion and the classifier gradient) under the slightly non-uniform initial spline. Once online updates begin, both ratios drop below $1.0$ and remain near $0.91$ throughout training, corresponding to an approximately $9\%$ simultaneous reduction in both single-sequence second moments relative to uniform path sampling in $\tau$.
\item \textbf{Close late-stage balancing.} After a brief gap during early adaptation, the two relative second moments converge to nearly identical levels in late training: over the 2,081 logged training steps in $0.8$--$1.0\times 10^6$, the pooled ratios are $0.9102$ for diffusion and $0.9098$ for the classifier gradient (a gap below $0.001$; per-step batch ratios average $0.910\pm 0.005$ and $0.910\pm 0.006$, respectively, matching the EMA-normalized monitor averages of $0.910$ for both). This behavior is consistent with the interior minimax optimality condition $M_g(r_{\xi^*})/M_g(1)=M_d(r_{\xi^*})/M_d(1)$ in \hyperref[app:opt]{Appendix D.2}.
\end{enumerate}
Because both numerator and uniform baseline are importance-weighted single-sequence estimates evaluated on the same stratified batches (rather than from an independent uniform-schedule training run), these diagnostics directly verify the online optimization dynamics of \eqref{df:25} on $(S,b)$ and $d_\tau$ without claiming full-backbone minibatch gradient variance reduction.

\subsection{Role separation between channel and output tables}\label{sec:embedding-results}
\begin{figure}[!htbp]
\centering
\includegraphics[width=\textwidth]{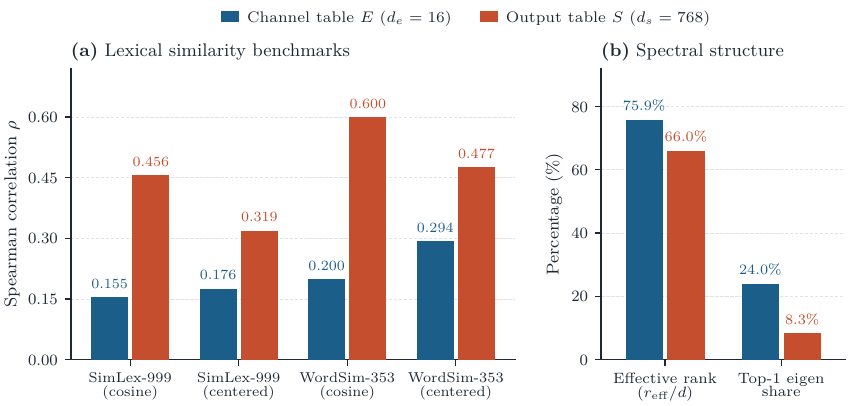}
\caption{Quantitative comparison of channel table $E$ (\textcolor{dfBlue}{blue}) and output table $S$ (\textcolor{dfTerra}{red}) at $10^6$ steps (EMA). \textbf{(a)} Output table $S$ achieves higher Spearman correlations than $E$ on SimLex-999 and WordSim-353 under both raw and mean-centered cosine similarity. \textbf{(b)} Spectral structure: $S$ spreads variance evenly across $d_s=768$ dimensions (top-1 eigenvalue share $8.3\%$), whereas $E$ occupies its $d_e=16$ sphere more compactly (top-1 share $24.0\%$).}\label{fig:embedding-bar}
\end{figure}

Figure~\ref{fig:embedding-bar} and Table~\ref{tab:embedding-analysis} examine whether the learned representations reflect the functional specialization motivated in the Abstract and Introduction---namely, a compact, geometrically separated channel space for continuous denoising alongside a higher-dimensional, semantically organized output space for contextual token prediction (formal definitions of effective rank and spherical nearest-neighbor distance appear in \hyperref[app:exp-eval]{Appendix E.3}). Constrained to $\|e_v\|_2=4$ in $d_e=16$ dimensions and supervised solely by $\Lnelbo$, the channel table $E$ utilizes most of its low-dimensional capacity---reaching an effective rank of $12.14$, or $75.9\%$ of its dimension, with a top-1 eigenvalue share of $24.0\%$---while exhibiting weak lexical similarity correlations ($0.155$ on SimLex-999 and $0.200$ on WordSim-353). By contrast, the output table $S$ resides in $d_s=768$ dimensions and receives joint variational and auxiliary cross-entropy supervision; it distributes variance broadly across dimensions (effective rank $507.19$, top-1 share $8.3\%$) and achieves markedly stronger lexical correlations both before and after mean-centering ($0.456$/$0.319$ on SimLex-999 and $0.600$/$0.477$ on WordSim-353).

Unit-sphere nearest-neighbor distance (NND) further indicates that decoupling avoids the severe channel collapse reported for variational-only baselines~\citep{langflow}: whereas Plaid collapses to a mean spherical NND of $0.058$, DecoDLM maintains a mean spherical NND of $0.148$ in $E$ ($2.56\times$ higher than Plaid) and $0.977$ in $S$, compared with $0.877$ for LangFlow and $1.124$ for discrete MDLM. Qualitative nearest neighbors align with this contrast: for \emph{cat}, $E$ retrieves subword fragments (\emph{sy, gi, vu, lu, moss}) reflecting low-dimensional channel packing, whereas $S$ retrieves semantically related animal nouns (\emph{cats, dog, rabbit, mouse, kitten}). While these post-hoc representation diagnostics are consistent with the intended role separation rather than constituting a controlled ablation of tied versus decoupled tables, they demonstrate that the two tables converge to qualitatively distinct geometries under asymmetric supervision.

\begin{table}[!htbp]
\centering
\scriptsize
\setlength{\tabcolsep}{4pt}
\caption{Channel table $E$ vs.\ output table $S$ at step $10^6$ (EMA). Lexical correlations report Spearman's $\rho$ on covered word pairs (SimLex-999: 963/999; WordSim-353: 329/353) under cosine and mean-centered cosine similarity.}\label{tab:embedding-analysis}
\begin{tabular}{@{}lcc@{}}
\toprule
Property & Channel table $E$ ($d_e{=}16$) & Output table $S$ ($d_s{=}768$)\\\midrule
Mean row norm / mean vector norm & 4.000 / 2.021 & 7.219 / 3.014\\
Effective rank / top-1 eigen fraction & 12.14 / 0.240 & 507.19 / 0.083\\
Spherical NND (mean / median) & 0.148 / 0.113 & \textbf{0.977} / \textbf{1.052}\\
SimLex-999 $\rho$ (cosine / centered) & 0.155 / 0.176 & \textbf{0.456} / \textbf{0.319}\\
WordSim-353 $\rho$ (cosine / centered) & 0.200 / 0.294 & \textbf{0.600} / \textbf{0.477}\\\midrule
NN(\emph{cat}) & sy, gi, vu, lu, moss & cats, dog, rabbit, mouse, kitten\\
NN(\emph{king}) & parker, moore, knox, anders, phillips & queen, monarch, bishop, prince, pope\\
NN(\emph{happy}) & safe, fresh, true, strong, false & unhappy, happier, pleased, delighted, thrilled\\
NN(\emph{doctor}) & doctors, dentist, surgeon, physician, gp & physician, doctors, surgeon, dentist, psychiatrist\\\bottomrule
\end{tabular}
\end{table}
\FloatBarrier

\section{Related work}
\subsection{Representation spaces for language diffusion}
Gaussian diffusion models learn data distributions through iterative denoising, while probability-flow ODEs and flow matching formulate generation via continuous velocity fields~\citep{ddpm,scoreode,lipman}. Adapting these frameworks to language hinges on representing uncertain tokens along the trajectory. Discrete diffusion models transition directly over discrete tokens or mask states~\citep{d3pm,sedd,mdlm}, and block diffusion hybridizes intra-block parallel denoising with inter-block autoregression~\citep{blockdiff}.

Continuous language diffusion models either corrupt token embeddings directly~\citep{diffusionlm,diffuseq} or denoise encoder-derived contextual latents~\citep{latentlm,tencdm,jpegdlm}, with Predictive-State Flows further separating block-level predictive state from token realization~\citep{psf}. Whereas ELF evolves predominantly in continuous space before a final token readout~\citep{elf}, CDCD and LangFlow predict token distributions at every denoising step to form continuous velocity updates~\citep{cdcd,langflow}. DecoDLM builds on this categorical-readout paradigm, where a single token distribution governs both continuous state updates and the features passed forward via self-conditioning.

\subsection{Embedding learning and self-conditioning}
In continuous diffusion, channel geometry controls how much token identity survives Gaussian corruption. Prior approaches stabilize or learn channel geometry via anchor losses (Difformer~\citep{difformer}), spherical stochastic localization~\citep{dslchannel,dsl}, or direct variational-bound optimization (Plaid and RePlaid~\citep{plaid,replaid}). When token-level supervision is added, parameter routing becomes critical: TIBF supervises probabilities over fixed embeddings~\citep{tibf}, LDLM examines joint encoder--denoiser--decoder training~\citep{ldlm}, and LangDiT analyzes gradient flow through a local likelihood branch~\citep{langdit}.

Self-conditioning conditions the denoiser on its previous estimate~\citep{analogbits,sed}, either as explicit token probabilities or as expected embeddings~\citep{tess,langflow,law}. Subsequent analyses highlight how self-conditioning interacts with embedding geometry, state--prediction alignment~\citep{softfeedback,designspace,untiedsc}, and repetition attractors that generative perplexity alone may mask~\citep{scattractor}. Because output embeddings in language models acquire rich predictive features from contextual token supervision~\citep{presswolf,inan}, DecoDLM decouples the channel and output embedding tables, passing both expected embeddings in self-conditioning while restricting auxiliary cross-entropy to the predictor.

\subsection{Noise scheduling and generation discretization}
Noise schedules generally follow two paradigms. Information-theoretic methods leverage the Gaussian I--MMSE relation~\citep{immse,palomar} and noise-path cross-entropy identities~\citep{conservation} to allocate samples or grid nodes by information gain~\citep{infonoise,entropic} or constant distribution-change rate~\citep{constant}; in language diffusion, LangFlow fits a Gumbel schedule to equalize token information increments~\citep{langflow}. Variance-reduction methods instead adapt sampling densities to minimize finite-sample estimator variance: Improved DDPM weights timesteps by second moments of loss~\citep{nichol2021improved}, VDM and RePlaid optimize continuous schedule shapes from variational-bound variance~\citep{vdm,replaid}, and importance-sampling methods also target stochastic gradient variance~\citep{isgrad,kimtime}. Under joint variational and auxiliary supervision, a single noise draw affects both the diffusion integral and the classifier update; DecoDLM bridges both criteria via a uniform-normalized minimax second-moment schedule.

For fixed-budget generation, discretization methods either optimize sampling nodes directly~\citep{ays,steptune} or derive grids from the training schedule via distribution quantiles~\citep{langflow} or reverse time steps~\citep{replaid}. DecoDLM follows the latter principle by placing generation nodes at uniform time quantiles of its learned minimax training density.

\section{Limitations}
\paragraph{Output-table self-conditioning signal.}
Although $p_iS$ aggregates output embedding features of candidate tokens, $S$ can also absorb token-frequency statistics. The linear logit identity in Section~\ref{sec:feedback} and lexical similarity benchmarks establish semantic enrichment in $S$, but isolating the causal contribution of semantic versus frequency information during generation requires targeted intervention experiments.

\paragraph{Theoretical scope of minimax scheduling.}
The closed-form minimax density in Section~\ref{sec:schedule} applies to single-draw importance sampling at fixed parameters and endpoints, with gradient statistics restricted to the token classifier $(S,b)$. Online estimation over a finite-dimensional curve $Q_\psi$ with moving-average baselines approximates this optimum without guaranteeing step-by-step optimality or variance reduction for full-backbone minibatch gradients. Moreover, equal training probability across generation intervals does not guarantee uniform ODE discretization error.

\paragraph{Empirical scope.}
Our experiments evaluate a single-seed LM1B model trained for $10^6$ steps at fixed sequence length $L=128$. Scaling to longer-context corpora such as OpenWebText and conducting controlled ablations isolating dual-table self-conditioning from minimax scheduling remain important directions for future work. In addition, GPT-2 Large GenPPL and within-sequence lexical diversity metrics do not capture long-range discourse coherence.

\section{Conclusion}
We presented DecoDLM, a continuous diffusion language model built around two complementary mechanisms: decoupling channel geometry from output token embeddings via dual-table self-conditioning with asymmetric gradient routing, and coordinating joint variational and auxiliary cross-entropy supervision via online minimax second-moment scheduling. By using a single predicted token distribution to construct both the continuous velocity estimate $p_iE$ and the expected output embedding $p_iS$, DecoDLM propagates richer predictive features across denoising steps without expanding the continuous state space or routing auxiliary cross-entropy gradients into the channel table. On LM1B under the aligned LangFlow protocol, our 113.3M-parameter DecoDLM achieves lower perplexity upper bounds than LangFlow under both evaluation methods---$37.34$ versus $44.2$ NELBO PPL and $39.70$ versus $45.3$ attached probability-flow ODE PPL---and competitive unconditional generation quality, reaching $78.26$ GenPPL with deterministic ODE sampling and $55.28$ with DDPM ancestral sampling while lowering fixed-temperature GenPPL across sampling budgets and improving the ODE quality--diversity trade-off near data entropy. Empirical diagnostics further show that the learned schedule simultaneously lowers and closely balances the relative second moments of both training objectives relative to uniform sampling, and that the channel and output tables develop distinct geometric and lexical structures consistent with their decoupled roles.
\FloatBarrier
\bibliographystyle{plainnat}
\numberedreferences
\begingroup\small\linespread{0.97}\selectfont\raggedright\setlength{\bibsep}{1pt plus .5pt minus .5pt}
\bibliography{decodlm}
\endgroup
\clearpage
\appendix
\section*{Appendix A\quad Gaussian paths and the diffusion integral}
\subsection*{A.1\quad Velocity of the interpolation}\label{app:velocity}
For $\mathbf{y}_a=a\mathbf{x}+\boldsymbol{\varepsilon}$, hold $\mathbf{x},\boldsymbol{\varepsilon}$ fixed across $a$ and let $\langle\cdot,\cdot\rangle_F$ denote the Frobenius inner product. For a smooth compactly supported function $f_0$, the chain rule and conditioning on $\mathbf{y}_a$ give
\[
 \frac{d}{da}\E f_0(\mathbf{y}_a)=\E\langle\nabla f_0(\mathbf{y}_a),\mathbf{x}\rangle_F
 =\E\langle\nabla f_0(\mathbf{y}_a),\E[\mathbf{x}\mid \mathbf{y}_a]\rangle_F .
\]

Write $\varphi_a$ for the density of $\mathbf{y}_a$ and $v_a(y)=\E[\mathbf{x}\mid \mathbf{y}_a=y]$. Integration by parts has no boundary term because $f_0$ has compact support. Thus
\[
 \int f_0\,\partial_a\varphi_a\,dy
 =\int\langle\nabla f_0,v_a\rangle_F\varphi_a\,dy
 =-\int f_0\,\nabla_y\cdot(\varphi_a v_a)\,dy .
\]
Since this holds for all $f_0$, $\partial_a\varphi_a+\nabla_y\cdot(\varphi_a v_a)=0$ in the weak sense. Thus $v_a$ transports the marginal densities of the interpolation as required in Section~\ref{sec:velocity}.
\subsection*{A.2\quad Reverse Gaussian transitions}\label{app:reverse}
We use a Gaussian Markov forward process with the same one-time marginals as the interpolation in Section~\ref{sec:velocity}. Let $Q$ and $P$ denote the forward and generative path laws on $\gmin=\nu_0<\cdots<\nu_n=\gmax$, writing $\mathbf{z}_{\nu_0:\nu_n}=(\mathbf{z}_{\nu_0},\ldots,\mathbf{z}_{\nu_n})$ on the grid. The reverse kernel is $P_j(\mathbf{z}_{\nu_{j-1}}\mid \mathbf{z}_{\nu_j})$ and the decoder uses \eqref{df:3}, where $\chi$ is either zero or computed solely from the current state $\mathbf{z}_{\nu_j}$ via a first pass so the transition remains Markovian. We condition on independent self-conditioning switches and dropout masks; convexity of the negative logarithm extends the averaged bound to the mixture.
 
Multiplying and dividing the marginal likelihood integrand by the forward density and applying Jensen's inequality gives
\[
 -\frac1L\log P(X)
 \leq \frac1L\E_{Q(\cdot\mid X)}
 \log\frac{Q(\mathbf{z}_{\nu_0:\nu_n}\mid X)}
 {P(\mathbf{z}_{\nu_n})\prod_{j=1}^n P_j(\mathbf{z}_{\nu_{j-1}}\mid \mathbf{z}_{\nu_j})\,P(X\mid \mathbf{z}_{\nu_0})} .
\]
Reverse factorization of the conditional Markov chain gives $Q(\mathbf{z}_{\nu_n}\mid X)\prod_j Q(\mathbf{z}_{\nu_{j-1}}\mid \mathbf{z}_{\nu_j},X)$. Taking expectations yields the prior, the reverse transition divergences and the decoder loss.
 
For adjacent noise levels ${\nu}=\nu_{j-1}<\nu^\prime=\nu_j$, write $\alpha_{\nu^\prime\mid\nu}=\alpha_{\nu^\prime}/\alpha_{\nu}$ and $\delta^2=1-\alpha_{\nu^\prime\mid\nu}^2$. Given $X$, $\mathbf{z}_{\nu}$ has mean $\alpha_{\nu} \mathbf{x}$ and covariance $\sigma_{\nu}^2 I$. Since $\mathbf{z}_{\nu^\prime}=\alpha_{\nu^\prime\mid\nu} \mathbf{z}_{\nu}+\delta\boldsymbol{\varepsilon}'$ with independent standard Gaussian $\boldsymbol{\varepsilon}'$, their cross-covariance is $\alpha_{\nu^\prime\mid\nu}\sigma_{\nu}^2 I$. Gaussian conditioning gives
\[
 Q(\mathbf{z}_{\nu}\mid \mathbf{z}_{\nu^\prime},X)=\N\left(
 \frac{\alpha_{\nu^\prime\mid\nu}\sigma_{\nu}^2}{\sigma_{\nu^\prime}^2}\mathbf{z}_{\nu^\prime}+
 \frac{\alpha_{\nu}\delta^2}{\sigma_{\nu^\prime}^2}\mathbf{x},\
 \frac{\delta^2\sigma_{\nu}^2}{\sigma_{\nu^\prime}^2}I\right).
\]
Replacing $\mathbf{x}$ by $\widehat{\mathbf{x}}(\nu^\prime)=pE$ in the mean leaves the covariance unchanged. Divide the squared mean difference $\alpha_{\nu}^2\delta^4\|\mathbf{x}-\widehat{\mathbf{x}}(\nu^\prime)\|_F^2/\sigma_{\nu^\prime}^4$ by twice the common scalar variance. Since $\alpha_{\nu}^2\delta^2=\alpha_{\nu}^2-\alpha_{\nu^\prime}^2=\alpha_{\nu}^2\sigma_{\nu^\prime}^2-\alpha_{\nu^\prime}^2\sigma_{\nu}^2$, we obtain
\[
 \frac{\KL(Q\Vert P_j)}{L}
 =\frac{\alpha_{\nu}^2\delta^2}{2L\sigma_{\nu}^2\sigma_{\nu^\prime}^2}\|\mathbf{x}-\widehat{\mathbf{x}}(\nu^\prime)\|_F^2
 =\frac{e^{-{\nu}}-e^{-\nu^\prime}}{2L}\|\mathbf{x}-\widehat{\mathbf{x}}(\nu^\prime)\|_F^2 .
\]
Since $e^{-{\nu}}-e^{-\nu^\prime}=\int_{\nu}^{\nu^\prime} e^{-\gamma}d\gamma$, taking the mesh to zero yields
\[
 \lim_{n\to\infty}\sum_j\frac1L\E\KL(Q(\mathbf{z}_{\nu_{j-1}}\mid \mathbf{z}_{\nu_j},X)\Vert P_j)
 =\frac1{2L}\int_{\gmin}^{\gmax} e^{-\gamma}\E_\gamma\|\mathbf{x}-pE\|_F^2\,d\gamma .
\]
This derivation uses a current-observation reverse kernel. Multi-step generation reuses the preceding step's prediction, so the bound does not directly evaluate its output likelihood.
\setcounter{equation}{0}
\renewcommand{\theequation}{A.\arabic{equation}}
\renewcommand{\theHequation}{A.\arabic{equation}}
\subsection*{A.3\quad Decomposition of the variational bound}\label{app:decomp}
Let $s=e^{-\gamma}$ be the signal-to-noise ratio. For the prior term, the Gaussian KL per token is $\{\alpha_{\gmax}^2\|\mathbf{x}\|_F^2/L+d_e(\sigma_{\gmax}^2-1-\log\sigma_{\gmax}^2)\}/2$. Using $\|\mathbf{x}\|_F^2=Ld_e$ and $\alpha_{\gmax}^2+\sigma_{\gmax}^2=1$ gives
\begin{equation}\label{df:11}
 \Lprior(\gmax)=\frac1L\E_X\KL\big(\N(\alpha_{\gmax} \mathbf{x},\sigma_{\gmax}^2 I)\Vert\N(0,I)\big)
 =-\frac{d_e}{2}\log\sigma_{\gmax}^2 .
\end{equation}
To see what a squared velocity loss constrains, fix the observation $(\mathbf{z}_\gamma,\gamma)$ and independent predictor randomness $\omega$ (dropout masks and self-conditioning switch). Write the residual at position $i$ as $e_{X_i}-p_iE=(e_{X_i}-q_iE)+(q_i-p_i)E$. Given $(\mathbf{z}_\gamma,\gamma,\omega)$, $p_i$ is determined while $X_i$ retains posterior $q_i$ because $\omega$ is independent of $X$. By \eqref{df:17}, the first term has conditional mean zero and the second is fixed, so the cross term vanishes in expectation:
\begin{equation}\label{eq:velocity-risk}
 \E[\|e_{X_i}-p_iE\|_2^2\mid \mathbf{z}_\gamma,\gamma,\omega]
 =\E[\|e_{X_i}-q_iE\|_2^2\mid \mathbf{z}_\gamma,\gamma]
 +\|(p_i-q_i)E\|_2^2 .
\end{equation}
Summing \eqref{eq:velocity-risk} over positions, averaging over observations and predictor randomness, and multiplying by $e^{-\gamma}/(2L)$ separates the diffusion integrand into two terms,
\begin{equation}\label{df:13}
 D(\gamma)=\frac{e^{-\gamma}}{2L}\E_\gamma\|\mathbf{x}-m\|_F^2+
 \frac{e^{-\gamma}}{2L}\E_\gamma\|m-pE\|_F^2 .
\end{equation}
Let $J(\gamma)=H(X\mid \mathbf{y}_a)/L$ be the joint conditional entropy of the sequence normalized by its length. Since $\mathbf{x}$ is deterministic given $X$ and mediates the observation, $I(X;\mathbf{y}_a)=I(\mathbf{x};\mathbf{y}_a)$. Thus $J(\gamma)=[H(X)-I(\mathbf{x};\mathbf{y}_a)]/L$. Applying I--MMSE at fixed $E$ and using $ds/d\gamma=-e^{-\gamma}$ gives~\citep{immse}
\begin{equation}\label{df:14}
 \frac{d I(\mathbf{x};\sqrt{s}\mathbf{x}+\boldsymbol{\varepsilon})}{ds}=\frac12\E_\gamma\|\mathbf{x}-m\|_F^2,\qquad
 J'(\gamma)=\frac{e^{-\gamma}}{2L}\E_\gamma\|\mathbf{x}-m\|_F^2 .
\end{equation}
Denote the integral of the second term of \eqref{df:13} by $K_{\mathrm{vel}}$. The first term is $J'(\gamma)$ by \eqref{df:14}, so integration gives
\[
 \int_{\gmin}^{\gmax} D(\gamma)\,d\gamma=J(\gmax)-J(\gmin)+K_{\mathrm{vel}},\qquad
 K_{\mathrm{vel}}=\frac1{2L}\int_{\gmin}^{\gmax} e^{-\gamma}\E_\gamma\|m-pE\|_F^2\,d\gamma .
\]
Let $\mathsf P_{\gmax}$ be the terminal marginal, with density $q_{\gmax}(z)$, conditional density $q_{\gmax}(z\mid X)$ given $X$, and standard Gaussian reference density $p_0(z)$. Splitting $\log[q_{\gmax}(z\mid X)/p_0(z)]$ at $q_{\gmax}(z)$ and taking expectations gives $L \Lprior(\gmax)=I(X;\mathbf{z}_{\gmax})+\KL(\mathsf P_{\gmax}\Vert\N(0,I))$. Since $I(X;\mathbf{z}_{\gmax})=H(X)-LJ(\gmax)$,
\begin{equation}\label{df:15}
 \Lprior(\gmax)=H(X)/L-J(\gmax)+\KL(\mathsf P_{\gmax}\Vert\N(0,I))/L .
\end{equation}
The factorized decoder incurs a further cost. Write $q^{\rm joint}_\gamma$ for the conditional law of the sequence. Expanding the log of the product gives the conditional total correlation per token~\citep{replaid},
\[
 T(\gamma)=\frac1L\E_\gamma\KL\left(q^{\rm joint}_\gamma\,\middle\Vert\,\prod_i q_i\right)
 =\frac1L\sum_i H(X_i\mid \mathbf{z}_\gamma)-J(\gamma)\ge0 .
\]
Consequently $C(\gmin)=J(\gmin)+T(\gmin)+K(\gmin)$. Substituting the three terms yields
\[
\begin{aligned}
 \Lnelbo={}&\underbrace{H(X)/L-J(\gmax)+\KL(\mathsf P_{\gmax}\Vert\N(0,I))/L}_{\Lprior(\gmax)}\\
 &+\underbrace{J(\gmin)+T(\gmin)+K(\gmin)}_{C(\gmin)}
 +\underbrace{J(\gmax)-J(\gmin)+K_{\mathrm{vel}}}_{\int_{\gmin}^{\gmax} D(\gamma)\,d\gamma}.
\end{aligned}
\]
Canceling the two endpoint entropies yields
\begin{equation}\label{df:16}
 \boxed{\Lnelbo=H(X)/L+\KL(\mathsf P_{\gmax}\Vert\N(0,I))/L+T(\gmin)+K(\gmin)+K_{\mathrm{vel}}.}
\end{equation}

For fixed channel and endpoints, only $K(\gmin)$ and $K_{\mathrm{vel}}$ depend on the predictions. The former measures token distribution error at decoding, and the latter integrates the error of the expected channel embedding along the path. Changing $E$ also changes the observations and their posterior, potentially affecting every term except $H(X)/L$. Thus $E$ and the endpoints jointly affect the bound through the observation channel (\hyperref[app:path]{Appendix D.1}).
\setcounter{equation}{0}
\renewcommand{\theequation}{B.\arabic{equation}}
\renewcommand{\theHequation}{B.\arabic{equation}}
\section*{Appendix B\quad Asymmetric supervision and joint gradient computation}
\subsection*{B.1\quad Gradient decomposition for the channel embeddings}\label{app:channel}
Let $\Pi$ be the one-hot label matrix, $\mathbf{x}=\Pi E$, $\Delta_p=\Pi-p$, $\Delta_e=\Delta_p E$ and $\omega_{\tau}=2Aa/L$. At fixed noise and endpoints, $d_{\tau}=\omega_{\tau}\|\Delta_e\|_F^2/2$. Applying the product rule with first-pass self-conditioning held fixed gives
\begin{align}
 \mathrm d\Delta_e&=\Delta_p\,\mathrm dE-(\mathrm dp)E,\\
 \mathrm d(d_{\tau})&=\omega_{\tau} \langle \Delta_p^\top \Delta_e,\mathrm dE\rangle_F
             -\omega_{\tau} \langle \Delta_e E^\top,\mathrm dp\rangle_F .\label{eq:channel-differential}
\end{align}
The first term acts directly on the channel geometry. The second captures changes in the predicted probabilities $p$ as the channel or predictor parameters vary. With $\mathcal J^*$ denoting the adjoint of the indicated Jacobian,
\begin{equation}
 \partial_E^{\rm sg}d_{\tau}=\omega_{\tau} [\Delta_p^\top \Delta_e-\mathcal J_{p,E}^*(\Delta_e E^\top)],\qquad
 \partial_\phi^{\rm sg}d_{\tau}=-\omega_{\tau} \mathcal J_{p,\phi}^*(\Delta_e E^\top).
\end{equation}
Here $\mathcal J_{p,E}$ includes the paths $E\to \mathbf{z}_\gamma\to u$ and $E\to (\mathbf{z}_\gamma,E)\to g$. The reconstruction term $C(\gmin)$ also updates $E$ through the noisy observation and the local logit.
 
Set $n_v=\tilde e_v/\|\tilde e_v\|_2$. Differentiating the normalization maps a combined row gradient $G_{e_v}$ to
\begin{equation}
 G_{\tilde e_v}=\frac{\sqrt{d_e}}{\|\tilde e_v\|_2}
 \left[G_{e_v}-(G_{e_v}n_v^\top)n_v\right].
\end{equation}
Hence $G_{\tilde e_v}n_v^\top=0$ for the raw gradient. After the optimizer updates $\tilde e_v$, row normalization enforces $\|e_v\|_2=\sqrt{d_e}$.
\subsection*{B.2\quad Joint supervision of the output embedding table}\label{app:context}
For $\mathbf{o}_i=g_i+u_iS^\top+b$, let $\mathcal J_i=\operatorname{diag}(p_i)-p_i^\top p_i$. Applying the softmax Jacobian in \eqref{eq:channel-differential} and comparing with $c_{\tau}=L^{-1}\sum_i\ell_i$ gives
\begin{equation}
 \partial_{\mathbf{o}_i}d_{\tau}=-\omega_{\tau} (\Delta_e)_i E^\top \mathcal J_i,\qquad
 \partial_{\mathbf{o}_i}c_{\tau}=(p_i-\Pi_i)/L .
\end{equation}
Let $R$ have rows $R_i=\partial_{\mathbf{o}_i}d_{\tau}+\lambda\partial_{\mathbf{o}_i}c_{\tau}$. Since the contextual logits are $u_iS^\top+b$, the joint gradients on $s_v$ and $b_v$ are $\sum_i R_i(v)u_i$ and $\sum_i R_i(v)$, respectively. Both losses train the backbone. Only the variational objective updates the channel embeddings.

\subsection*{B.3\quad Computing the joint classifier gradient norm for one sequence}\label{app:gram}
Let $G_{d,\tau}=\partial^{\rm sg}_{S,b}d_{\tau}$ and $G_{c,\tau}=\partial^{\rm sg}_{S,b}c_{\tau}$. Expanding the squared norm of $G_{\tau}=G_{d,\tau}+\lambda G_{c,\tau}$ yields
\[
 \|G_{\tau}\|_F^2=\|G_{d,\tau}\|_F^2+2\lambda\langle G_{d,\tau},G_{c,\tau}\rangle_F+\lambda^2\|G_{c,\tau}\|_F^2 .
\]
The inner product captures the extent to which the two gradients reinforce or offset one another.
Let $H_+$ have rows $[u_i,1]$, where the last entry accounts for the bias. With self-conditioning held fixed, the contextual logits are linear in the concatenated parameters $(S,b)$. Applying the chain rule and cyclically permuting the trace gives
\[
 G_{\tau}=R^\top H_+,\qquad
 \|G_{\tau}\|_F^2=\operatorname{tr}(H_+^\top RR^\top H_+)
 =\langle RR^\top, H_+H_+^\top\rangle_F .
\]
For a partition of the vocabulary into blocks $I$, $RR^\top=\sum_I R_{:,I}R_{:,I}^\top$. Both Gram matrices have size $L\times L$, so we can retain all cross-position terms without storing a separate joint classifier gradient for each sequence. Each block contains at most 2,048 vocabulary entries. The scheduler evaluates this analytic statistic in FP32 to estimate the squared per-sequence gradient norm under mixed-precision training.

\section*{Appendix C\quad Change of variables for ODE evaluation}\label{app:ode}
Restrict the state to $n_{\rm tok}$ valid positions ($n_{\rm tok}=L$ for packed fixed-length sequences without padding) and set $D_0=n_{\rm tok}d_e$. Use $\mathbf{y}_{a_{\max}}=a_{\max}\mathbf{x}+\boldsymbol{\varepsilon}$ as a latent variable with conditional density $q_{\gmin}^{\mathbf{y}}$. Let $p_{\gmin}^{\mathbf{y}}$ be the model density induced by the flow. Applying Jensen's inequality to the marginal likelihood with proposal $q_{\gmin}^{\mathbf{y}}$ gives
\[
 -\log P_{\rm ODE}(X)\le
 \E_{q_{\gmin}^{\mathbf{y}}}\left[\sum_i\ell_i(\gmin)-\log p_{\gmin}^{\mathbf{y}}(\mathbf{y}_{a_{\max}})\right]
 -\tfrac{D_0}{2}\log(2\pi e).
\]
The last term subtracts the conditional entropy of unit Gaussian noise. At evaluation the first-pass prediction $p^{(0)}(\mathbf z)$ uses zero self-conditioning and the second pass uses the self-conditioning input computed from that same observation. At fixed $\gamma$, write
\[
\begin{aligned}
 \chi(\mathbf z)&=[p^{(0)}(\mathbf z)E;p^{(0)}(\mathbf z)S],\quad
 V_\gamma(\mathbf z,\chi)=p_\phi(\cdot\mid\mathbf z,\gamma,\chi;E)E,\\
 \hat v_a(\mathbf y)&=V_\gamma(\mathbf z,\chi(\mathbf z)),\qquad \mathbf z=\sigma_\gamma\mathbf y,\\
 D_{\mathbf z}[V_\gamma(\mathbf z,\chi(\mathbf z))]&=\partial_{\mathbf z}V_\gamma+
                   (\partial_\chi V_\gamma)D_{\mathbf z}\chi .
\end{aligned}
\]
Here $D_{\mathbf z}$ denotes a total input derivative and $\partial$ a partial derivative. The first term captures the direct effect of the observation and the second includes both self-conditioning paths. Let $J_a^{\mathrm{flow}}=\partial \mathbf{y}_a/\partial \mathbf{y}_{a_{\max}}$ be the Jacobian of the smooth invertible flow. Differentiating the ODE and applying the log determinant identity gives
\[
 \partial_a J_a^{\mathrm{flow}}=(\partial_{\mathbf{y}}\hat v_a)J_a^{\mathrm{flow}},\qquad
 \partial_a\log|\det J_a^{\mathrm{flow}}|
 =\operatorname{tr}((J_a^{\mathrm{flow}})^{-1}\partial_a J_a^{\mathrm{flow}})
 =\nabla_{\mathbf{y}}\cdot\hat v_a .
\]
The terminal map $\mathbf{z}_{\gmax}=\sigma_{\gmax}\mathbf{y}_{a_{\min}}$ contributes the additional determinant $\sigma_{\gmax}^{D_0}$. Thus for standard Gaussian density $p_0$,
\[
 \log p_{\gmin}^{\mathbf{y}}(\mathbf{y}_{a_{\max}})=\log p_0(\sigma_{\gmax}\mathbf{y}_{a_{\min}})+D_0\log\sigma_{\gmax}
 +\int_{a_{\max}}^{a_{\min}}\nabla_{\mathbf{y}}\cdot\hat v_a(\mathbf{y}_a)\,da .
\]
Substituting the Gaussian density and cancelling the $\log(2\pi)$ terms gives the sequence estimator
\[
 \sum_i\ell_i(\gmin)-\int_{a_{\max}}^{a_{\min}}\nabla_{\mathbf{y}}\cdot\hat v_a(\mathbf{y}_a)\,da
 +\frac{\sigma_{\gmax}^2}{2}\|\mathbf{y}_{a_{\min}}\|_F^2-\frac{D_0}{2}(1+\log\sigma_{\gmax}^2).
\]
The integral runs toward decreasing $a$. Vectorize the valid positions and denote the total input Jacobian above by $J_{\mathbf z}$. Since $\mathbf z=\sigma_\gamma\mathbf y$ and $\E[\eta\eta^\top]=I$,
\[
 \nabla_{\mathbf y}\cdot\hat v_a=\sigma_\gamma\operatorname{tr}J_{\mathbf z}
 =\sigma_\gamma\E_\eta[\eta^\top J_{\mathbf z}\eta],\qquad \eta\sim\N(0,I_{D_0}).
\]
At each velocity evaluation we draw one independent Gaussian vector and compute a vector--Jacobian product that differentiates through both expected embeddings in $\chi(\mathbf z)$~\citep{replaid}, yielding an unbiased trace estimate at a given state. In practice, numerical integration (e.g., second-order Heun steps on the learned quantile grid~\citep{langflow}) and stochastic trace estimation yield an approximation to this bound.
\setcounter{equation}{0}
\renewcommand{\theequation}{D.\arabic{equation}}
\renewcommand{\theHequation}{D.\arabic{equation}}
\section*{Appendix D\quad Minimax second-moment scheduling and training estimators}
\subsection*{D.1\quad Path coordinate and endpoint gradients}\label{app:path}
Under the forward process in \eqref{df:1}, the noisy embedding $z_i$ given $X_i=v$ and $\gamma$ follows $\N(\alpha_\gamma e_v,\sigma_\gamma^2 I)$. To compare the observation distributions of two tokens across noise levels, we measure the distance between their centers in units of the noise standard deviation,
\[
 \frac{\|\alpha_\gamma e_v-\alpha_\gamma e_w\|_2}{\sigma_\gamma}
 =a\|e_v-e_w\|_2,\qquad a=e^{-\gamma/2}.
\]
The same coordinate determines the weighting of auxiliary cross-entropy. At fixed $X,\boldsymbol{\varepsilon}$, let $\mathcal A(a)$ denote the arc length of the interpolation $\mathbf{y}_a$ from $a_{\min}$ to $a$. Equal row norms give
\[
 \mathcal A(a)=\int_{a_{\min}}^a\|\mathbf{x}\|_F\,du
 =\sqrt{Ld_e}\,(a-a_{\min}),\qquad
 \frac{d\mathcal A(a)}{\mathcal A(a_{\max})}=\frac{da}{A}=d\tau .
\]
Averaging $\ell_i$ over normalized arc length and then over positions and random draws yields \eqref{df:20}. This length refers to the forward interpolation at fixed noise. The speed of the generation ODE depends on the current prediction.
We differentiate the sampled bound at fixed $t$ and $\psi$ through the diffusion weight $Aa$, the noisy observation, the time encoding $\zeta_\gamma$, and the local logits, holding the first-pass self-conditioning input fixed.
At fixed endpoints, changing the shape parameters $\psi$ redistributes samples while preserving the weighted expectations. Moving the endpoints changes noise levels along the path according to $a=(1-\tau)a_{\min}+{\tau}a_{\max}$. Differentiating at fixed $\tau$ gives
\[
 \partial_{\gmin}\gamma=\frac{\tau a_{\max}}{a},\qquad
 \partial_{\gmax}\gamma=\frac{(1-\tau)a_{\min}}{a}.
\]
Both derivatives are nonnegative and sum to one. A common shift of the endpoints therefore shifts $\gamma$ by the same amount throughout the path.
For the derivative of the full integral, fix the model and $\psi$. At a given $\gamma$, $D(\gamma)$ has no further explicit dependence on the endpoints. Since $\gamma(0)=\gmax$ and $\gamma(1)=\gmin$, the integral is $-\int_0^1D(\gamma(t))\gamma'(t)\,dt$. Assuming differentiation and integration can be interchanged, the product rule for $\eta\in\{\gmin,\gmax\}$ gives
\[
\begin{aligned}
 \partial_\eta\int_{\gmin}^{\gmax}D(\gamma)\,d\gamma
 &=-\int_0^1\left[D'(\gamma)\partial_\eta\gamma\,\gamma'(t)
             +D(\gamma)\partial_t\partial_\eta\gamma\right]dt\\
 &=-\int_0^1\partial_t\!\left[D(\gamma(t))\partial_\eta\gamma(t)\right]dt\\
 &=-[D(\gamma(t))\partial_\eta\gamma(t)]_0^1
 =D(\gmax)\partial_\eta \gmax-D(\gmin)\partial_\eta \gmin .
\end{aligned}
\]
Since $\partial_{\gmax}\log\sigma_{\gmax}^2=\alpha_{\gmax}^2$, adding the prior and reconstruction derivatives yields
\[
 \partial_{\gmin}\Lnelbo=C'(\gmin)-D(\gmin),\qquad
 \partial_{\gmax}\Lnelbo=D(\gmax)-d_e\alpha_{\gmax}^2/2 .
\]
These identities describe boundary derivatives of the expected objective when the denoiser is differentiated as a function of noise. Training differentiates the batch estimator \eqref{df:27} (\hyperref[app:batch]{Appendix D.4}) with first-pass self-conditioning held fixed, excluding auxiliary cross-entropy from endpoint updates.
\subsection*{D.2\quad Second moments and the optimal sampling density}\label{app:opt}
Let $\widehat B_d=d_\tau^2$ and $\widehat B_g=\|G_\tau\|_F^2$ denote the sequence statistics before gradient clipping. Then $B_k(\tau)=\E[\widehat B_k\mid\tau]$.
Fix the model and endpoints, draw $\tau\sim r$ and let $j=1/r(\tau)$. Conditioning on $\tau$ gives
\[
 M_k(r)=\E_r[j^2 \widehat{B}_k]=\int_0^1 r(\tau)\frac{B_k(\tau)}{r(\tau)^2}\,d\tau
 =\int_0^1\frac{B_k(\tau)}{r(\tau)}\,d\tau .
\]
Importance weighting makes $\mu_d=\E_r[jd_{\tau}]$ and $\mu_g=\E_r[jG_{\tau}]$ independent of $r$. Vectorizing the matrix for the covariance gives
\[
 \operatorname{Var}_r(jd_{\tau})=M_d(r)-\mu_d^2,\qquad
 \operatorname{tr}\operatorname{Cov}_r(jG_{\tau})=M_g(r)-\|\mu_g\|_F^2 .
\]
Assume $B_g,B_d$ are continuous and positive. The maximum of the ratios equals the largest convex combination, attained by giving the larger ratio unit weight. With weight $\xi\in[0,1]$ on the gradient term, the combination is $\int_0^1 B_{\xi}(\tau)/r(\tau)\,d\tau$, where
\[
 B_{\xi}(\tau)=\xi\frac{B_g(\tau)}{M_g(1)}+(1-\xi)\frac{B_d(\tau)}{M_d(1)} .
\]
Every convex combination is bounded by the larger ratio. Applying Cauchy--Schwarz to $\sqrt{B_{\xi}/r}$ and $\sqrt r$ and using $\int_0^1 r(\tau)\,d\tau=1$ gives
\[
 \max_k\frac{M_k(r)}{M_k(1)}\ge\int_0^1\frac{B_{\xi}}{r}\,d\tau
 \ge\left(\int_0^1\sqrt{B_{\xi}}\,d\tau\right)^2=:D_*(\xi).
\]
Equality in the second inequality requires $\sqrt{B_{\xi}/r}$ to be proportional to $\sqrt r$. Solving for $r$ and normalizing gives
\begin{equation}\label{df:26}
 r_{\xi}(\tau)=\frac{\sqrt{B_{\xi}(\tau)}}{\int_0^1\sqrt{B_{\xi}(u)}\,du}.
\end{equation}
For fixed $\xi$, $r_{\xi}$ attains equality in the second inequality. Because $B_g,B_d$ are continuous and strictly positive on $[0,1]$, $D_*$ is continuously differentiable on $[0,1]$ and attains a global maximum $\xi^*\in[0,1]$. Differentiating with respect to $\xi$ gives
\[
 D_*'(\xi)=\left(\int_0^1\sqrt{B_{\xi}}\,d\tau\right)
 \int_0^1\frac{B_g/M_g(1)-B_d/M_d(1)}{\sqrt{B_{\xi}}}\,d\tau
 =\frac{M_g(r_{\xi})}{M_g(1)}-\frac{M_d(r_{\xi})}{M_d(1)} .
\]
If $0<\xi^*<1$, the derivative vanishes and the ratios agree. At $\xi^*=0$, the right derivative is nonpositive, so the diffusion ratio is at least as large and has unit weight. At $\xi^*=1$, the left derivative is nonnegative, so the gradient ratio is at least as large and has unit weight. In all three cases $r_{\xi^*}$ attains equality in both inequalities and solves \eqref{df:25}. Since $r=1$ is feasible, neither relative second moment exceeds one at the optimum.

\subsection*{D.3\quad Online estimation and updates of relative second moments}\label{app:online}
At any fixed density $r$, write the convex combination in \hyperref[app:opt]{Appendix D.2} as
\[
 \mathcal U(r,\xi)=\xi\frac{M_g(r)}{M_g(1)}+(1-\xi)\frac{M_d(r)}{M_d(1)},\qquad
 \partial_\xi\mathcal U(r,\xi)=\frac{M_g(r)}{M_g(1)}-\frac{M_d(r)}{M_d(1)} .
\]
Equation~\eqref{df:25} is equivalent to $\min_r\max_{\xi\in[0,1]}\mathcal U(r,\xi)$. The theoretical optimum ranges over all positive densities. In training we restrict $r$ to $r_\psi(\tau)=1/Q_\psi'(Q_\psi^{-1}(\tau))$ and use the current parameters to compute an ascent update for $\xi$ and a descent update for $\psi$.
We reuse diffusion samples to estimate $M_k(r)$ by the sample mean of $j^2\widehat B_k$ and $M_k(1)$ by a moving average of $j\widehat B_k$. Since $j=1/r(\tau)$,
\[
 \E_r[j\widehat{B}_k]=\int_0^1 B_k(\tau)\,d\tau=M_k(1),\qquad
 \E_r[(j^2-j)\widehat{B}_k]=M_k(r)-M_k(1).
\]
Let $\bar B_k$ estimate $M_k(1)$ and set $\delta_k=\operatorname{mean}[(j^2-j)\widehat B_k]/\bar B_k$. With exact references, $\E[\delta_k]=M_k(r)/M_k(1)-1$, so $\delta_g-\delta_d$ estimates $\partial_\xi\mathcal U$ without bias. Starting at $\xi_1=1/2$, update $u$ multiplies the two weights by their respective factors $\exp(\delta_k/\sqrt u)$ and normalizes. Taking their ratio cancels the normalizer, giving
\[
 \log\frac{\xi_{u+1}}{1-\xi_{u+1}}
 =\log\frac{\xi_u}{1-\xi_u}+\frac{\delta_g-\delta_d}{\sqrt{u}} .
\]
We initialize each reference with the first pooled mean of $j\widehat B_k$, then use a bias-corrected exponential moving average of prior means with decay $0.997$. Terms with a zero reference are skipped. With estimated references the difference only approximates the derivative; for post-hoc diagnostics (Section~\ref{sec:schedule-results}), we additionally compute window-pooled ratios $\sum j^2\widehat B_k/\sum j\widehat B_k$ so that numerator and denominator are evaluated over identical steps without early-training EMA lag.

To update $\psi$, differentiate the integral at fixed $\tau$. Since $B_k(\tau)$ does not depend on the sampling density at a fixed observation level,
\[
 \partial_\psi M_k=-\int_0^1\frac{B_k}{r}\partial_\psi\log r\,d\tau
 =\E_r[j^2\widehat{B}_k\,\partial_\psi(-\log r(\tau))].
\]
Using the pre-update weight $\xi_u$, we combine these estimates with weights $\xi_u/\bar B_g$ and $(1-\xi_u)/\bar B_d$ to approximate $\partial_\psi\mathcal U(r_\psi,\xi_u)$.
Although $\tau$ stays fixed in this derivative, its quantile $t$ changes with $\psi$. Differentiating $Q_\psi(t)=\tau$ gives $0=(\partial_\psi Q_\psi)|_t+j\,\partial_\psi t|_{\tau}$. Since $-\log r(\tau)=\log j$, the chain rule yields
\[
 \left.\partial_\psi[-\log r(\tau)]\right|_{\tau}
 =\left.\partial_\psi\log j\right|_t
 -\frac{\partial_t\log j}{j}\left.\partial_\psi Q_\psi\right|_t .
\]
All derivatives on the right are evaluated at the sampled $t$, so no numerical inversion is required.

We evaluate $F_\psi(t)=t+\sum_{m=1}^{24}v_m\sigmoid(w_m t+\kappa_m)$ in double precision, parameterizing positive $w_m,v_m$ in log space. Initially $w_m=7$, $v_m=1/24$ and $-\kappa_m/7$ are equally spaced on $[-0.1,1.1]$. We average warmup endpoint gradients over steps and curve statistics over diffusion examples. If an update violates $\gmin<\gmax$ at training precision, we retain the preceding endpoint pair.

\subsection*{D.4\quad Batch estimators and sample allocation}\label{app:batch}
Split $n$ sequences into a reconstruction group $\mathcal A_r$ of size $n_r$ and a diffusion group $\mathcal A_d$ of size $n_d$. Let $\ell_o^{\rm seq}$ be the mean reconstruction loss per token at $\gmin$ for sequence $o$ and let $y_o=j_od_{\tau_o}$ be its weighted diffusion loss. The batch estimators are
\begin{equation}\label{df:27}
\begin{aligned}
 \widehat{\mathcal L}_{\mathrm{NELBO}}&=\Lprior(\gmax)+\frac1{n_r}\sum_{o\in \mathcal A_r}\ell^{\rm seq}_o+\frac1{n_d}\sum_{o\in \mathcal A_d}y_o,\\
 \widehat{\mathcal L}_{\mathrm{aux}}&=\frac{1}{n_d}\sum_{o\in \mathcal A_d}j_o c_{\tau_o} .
\end{aligned}
\end{equation}
For the $n_d$ diffusion sequences, we sample one time uniformly from each of $n_d$ equal intervals in $[0,1]$, map them through $Q_\psi$ and randomly assign the positions to sequences for computing $jd_{\tau}$ and $jc_{\tau}$. Each time stratum has probability mass $1/n_d$, so averaging the stratum means recovers the integral. Normalizing each group by its global count across workers and microbatches preserves the relative weights of reconstruction and diffusion.
Before the AdamW update, we clip the two gradients in \eqref{df:21} separately to a maximum norm of one.

Let $\mathrm{sd}_r,\mathrm{sd}_d$ be the standard deviations of $\ell_o^{\rm seq}$ and $y_o$. Under independent sampling the variance of $\widehat{\mathcal L}_{\mathrm{NELBO}}$ is $\mathrm{sd}_r^2/n_r+\mathrm{sd}_d^2/(n-n_r)$. For positive deviations this expression is convex in $n_r$. Setting its derivative to zero gives
\[
 -\frac{\mathrm{sd}_r^2}{n_r^2}+\frac{\mathrm{sd}_d^2}{(n-n_r)^2}=0
 \quad\Longrightarrow\quad
 \frac{n_r}{n_d}=\frac{\mathrm{sd}_r}{\mathrm{sd}_d}.
\]
We use historical estimates and reserve at least one sequence for each term~\citep{replaid},
\[
 n_r=\operatorname{clip}\left(\operatorname{round}
 \left(n\frac{\widehat{\mathrm{sd}}_r}{\widehat{\mathrm{sd}}_r+\widehat{\mathrm{sd}}_d}\right),1,n-1\right),
 \qquad n_d=n-n_r.
\]
We split the batch equally if both estimated standard deviations vanish. The split targets the variance of the bound estimate alone. The joint classifier gradient influences sampling within the diffusion group. Each sequence has probability $p_{\mathrm{sc}}=1/4$ in our LM1B experiments of receiving self-conditioning regardless of its group. Sampling without replacement within a microbatch and stratifying the time draws introduce dependence across examples, so the independent-sampling allocation is approximate.

For each group $\iota\in\{r,d\}$ we track exponential moving averages $\bar m_\iota,\bar v_\iota$ of the sample mean and second raw moment with decay $0.997$. We update the correction factor as $\omega\gets0.997\omega+0.003$ and initialize all three quantities to $10^{-8}$. We use
\[
 \widehat{\mathrm{sd}}_\iota=\sqrt{\max\{0,\bar v_\iota/\omega-(\bar m_\iota/\omega)^2\}} .
\]
Reconstruction examples are balanced across workers and accumulation microbatches, rotating the remainder across workers.

Table~\ref{tab:updates} summarizes the parameter updates for each training signal.
\begin{table}[ht]
\centering
\caption{Parameter groups updated directly by each training signal.}\label{tab:updates}
\begin{tabular}{lccccc}
\toprule
Training signal & $\tilde E$ & $(S,b)$ & Backbone $\theta$ & Shape $\psi$ & Endpoints\\\midrule
Prior & No & No & No & No & $\gmax$\\
Reconstruction & Yes & Yes & Yes & No & $\gmin$\\
Diffusion & Yes & Yes & Yes & No & $\gmin,\gmax$\\
Auxiliary cross-entropy & No & Yes & Yes & No & No\\
Minimax scheduling & No & No & No & Yes & No\\\bottomrule
\end{tabular}
\end{table}

\section*{Appendix E\quad Experimental and implementation details}\label{app:exp-details}
\subsection*{E.1\quad Dataset preprocessing and splits}\label{app:exp-data}
Following the reference LangFlow preprocessing pipeline~\citep{langflow}, we tokenize LM1B~\citep{lm1b} with the standard (non-fast) uncased BERT WordPiece tokenizer ($V=30{,}522$)~\citep{bert}. Tokenization and sequence grouping are executed in two batched stages, each using 16 worker processes and batches of up to 1,000 sentences. Token ID 101 is appended to every sentence, and consecutive tokens are packed into blocks of 126 tokens bracketed at both ends by ID 101 to form fixed-length sequences of $L=128$ tokens; trailing remainders shorter than a complete block are discarded per grouping batch. This yields 7,087,835 training and 71,824 test sequences. Before shuffling, we hold out the final 70,879 training sequences at a sentence boundary for validation, leaving 7,016,956 sequences for training. The full test split is reserved strictly for final evaluation.

\subsection*{E.2\quad Architecture, initialization, precision, and optimization}\label{app:exp-train}
The denoiser uses a 12-layer diffusion Transformer backbone~\citep{peebles2023dit} of width $d_s=768$ with 12 attention heads, RoPE~\citep{roformer} on queries and keys, AdaLN-Zero conditioning, and dropout $0.1$ on attention and feedforward outputs. It combines a channel embedding table of dimension $d_e=16$ ($\|e_v\|_2=4$) with an output embedding table of dimension $d_s=768$, yielding a self-conditioning input of dimension $d_e+d_s=784$. The denoiser contains 113,317,338 trainable parameters, and the schedule adds 2 endpoint parameters and 72 curve parameters ($24\times 3$). Sinusoidal noise features follow Plaid~\citep{plaid}: for $\Omega_m=\exp(-5+10m/31)$ ($m=0,\ldots,31$), concatenating $\sin(\Omega_m\gamma)$ and $\cos(\Omega_m\gamma)$ produces the 64-dimensional vector $\zeta_\gamma$. The self-conditioning projection $W_{\rm sc}$ and all AdaLN-Zero modulation maps are initialized to zero; rows of $S$ are drawn from $\N(0,0.01^2)$ and $b=0$.

Training runs from scratch for $10^6$ steps (seed 1, $\lambda=1$) across four NVIDIA GeForce RTX 4090 D GPUs, accumulating two microbatches of 64 sequences per GPU (global batch size 512). Within each microbatch, 16 sequences ($p_{\mathrm{sc}}=1/4$) are sampled uniformly without replacement for dual-table self-conditioning (128 self-conditioned sequences per global batch). Following RePlaid~\citep{replaid}, we use a single AdamW optimizer~\citep{adamw} with $(\beta_1,\beta_2)=(0.9,0.999)$ and linear warmup $h_k=\min(1,(k-1)/2500)$ at step $k$: learning rates are $10^{-2}h_k$ for $\tilde E$ and $3\times 10^{-4}h_k$ for $\phi=(\theta,S,b)$, with separate gradient-norm clipping at $1.0$ per group; decoupled weight decay of $0.005$ is applied only to the noise endpoints.

All model parameters are stored in FP32. Input projections, residual stream additions, local logits $g_i$, token probabilities $p_i$, and both expected embeddings run in FP32; under BF16 autocast, Transformer blocks (including LayerNorm, attention, feedforward, and final AdaLN-Zero) and the output projection layer $(S,b)$ run in BF16; schedule computations, importance weights, and loss aggregation run in FP64. Schedule endpoints are initialized at $(\gmin,\gmax)\approx(-1.615,12.342)$ without fixed endpoint clamps. Statistics are pooled over the first 1,000 steps before the first schedule update at step 1,000 and updated every step thereafter with learning rates $0.001$ (endpoints) and $0.01$ (curve parameters $\psi$). Batch splitting between reconstruction and diffusion groups follows \hyperref[app:batch]{Appendix D.4}. Evaluation uses exponential moving averages (EMA) of model and schedule parameters with decay $\min(0.9999,(1+k)/(10+k))$ at step $k$. Table~\ref{tab:hyperparams} summarizes all key hyperparameters.

\begin{table}[!htbp]
\centering
\footnotesize
\setlength{\tabcolsep}{6pt}
\caption{Summary of LM1B architecture, optimization, and schedule hyperparameters.}\label{tab:hyperparams}
\begin{tabular}{@{}ll@{}}
\toprule
Category & Configuration\\\midrule
Vocabulary / sequence length & Uncased BERT WordPiece ($V=30{,}522$), fixed $L=128$\\
Backbone & 12-layer DiT, $d_s=768$, 12 heads, RoPE, AdaLN-Zero, dropout $0.1$\\
Embeddings \& self-conditioning & $d_e=16$ ($\|e_v\|_2=4$), $d_s=768$, $d_e+d_s=784$, $p_{\mathrm{sc}}=1/4$\\
Parameter count & 113,317,338 denoiser + 74 schedule (2 endpoints, 72 curve)\\
Noise encoding & 64-d Plaid sinusoidal, $\Omega_m=\exp(-5+10m/31)$, $m=0,\ldots,31$\\
Initialization & $W_{\rm sc}=0$, AdaLN modulations $=0$, $S\sim\N(0,0.01^2)$, $b=0$\\
Training budget \& batching & $10^6$ steps, seed 1, 4$\times$ RTX 4090 D, global batch 512 (2$\times$64/GPU)\\
Optimizer \& learning rates & AdamW $(\beta_1,\beta_2)=(0.9,0.999)$, 2,500-step warmup, clip $1.0$;\\
 & $\text{lr}(\tilde E)=10^{-2}$, $\text{lr}(\phi)=3\times 10^{-4}$, endpoint weight decay $0.005$\\
Auxiliary weight & $\lambda=1$\\
Schedule initialization \& updates & $(\gmin,\gmax)\approx(-1.615,12.342)$, warmup 1,000 steps, $\text{lr}=(0.001,0.01)$\\
EMA decay & $\min(0.9999,(1+k)/(10+k))$ at step $k$\\
Precision & Params/projections/logits/means FP32; DiT blocks BF16; schedule/loss FP64\\\bottomrule
\end{tabular}
\end{table}

\subsection*{E.3\quad Evaluation and scoring protocol}\label{app:exp-eval}
\paragraph{Validation and test NELBO.}
Every 1,250 steps we evaluate the EMA model and schedule on the full validation split (70,879 sequences) with dropout disabled and self-conditioning enabled on all sequences; reconstruction and stratified diffusion share one Gaussian draw per sequence (two denoiser calls per observation). Checkpoints are also saved every 50,000 steps. The checkpoint with lowest mean validation NELBO (step $10^6$) is evaluated on the full test split (71,824 sequences) in LangFlow's seed-1 shuffled loader order using exact low-endpoint reconstruction, same-time self-conditioning, and 16-row stratification with quantile draws clipped to $[10^{-5},1-10^{-5}]$. Per-token NELBO is exponentiated to report the variational perplexity bound.

\paragraph{Probability-flow ODE likelihood.}
On the same 71,824-sequence test split, we integrate from $\gmin$ to $\gmax$ using 128 second-order Heun steps on the learned quantile grid~\citep{langflow} in high-precision FP32 matmul mode. Each velocity evaluation recomputes the dual-table self-conditioning input from the current observation and differentiates through both expected embeddings in the Hutchinson divergence estimator~\citep{replaid} (\hyperref[app:ode]{Appendix C}).

\paragraph{Generation and GPT-2 Large GenPPL.}
All generation runs use seed 1 and sample 1,024 sequences of length 128 in generation batches of 16. Following the budget convention in Section~\ref{sec:setup}, each sampler advances across $N$ discretization steps on an $(N+1)$-node grid \eqref{df:28} and performs one terminal denoiser pass at $\gamma_N=\gmin$ for greedy readout ($N+1$ NFEs total), with ODE using one fewer step than SDE at the same nominal budget. Deterministic ODE sampling starts from $\mathbf{z}^{[0]}\sim\N(0,I)$ with $\chi^{[0]}=0$ and applies Euler updates \eqref{df:29}. DDPM ancestral sampling (SDE-DDPM, $T=0.9$) follows the closed-form reverse Gaussian posterior of \hyperref[app:reverse]{Appendix A.2}~\citep{vdm,plaid,langflow}: across each step $[\gamma_k,\gamma_{k+1}]$ with $\kappa_k=1-e^{\gamma_{k+1}-\gamma_k}$, $\mathbf{z}^{[k+1]}=\frac{\alpha_{\gamma_{k+1}}}{\alpha_{\gamma_k}}(1-\kappa_k)\mathbf{z}^{[k]}+\alpha_{\gamma_{k+1}}\kappa_k p^{[k]}E+\sigma_{\gamma_{k+1}}\sqrt{\kappa_k}\,\boldsymbol{\varepsilon}_k$ in FP64. Re-noising \texttt{elf} SDE sampling ($T=0.9$, $\Delta\gamma=0.1$) injects Gaussian noise to $\gamma_k+\Delta\gamma$, predicts token probabilities there, and steps in $\mathbf{y}_a$ from $\mathbf{z}^{[k]}$ to $\gamma_{k+1}$, followed by a final greedy readout.

Following LangFlow's GenPPL protocol~\citep{langflow}, BERT IDs are decoded retaining special tokens and retokenized with GPT-2 Large~\citep{gpttwo}, truncating to 128 tokens (the LM1B sequence length). The valid-target mask retains all non-EOS tokens plus the first EOS, scoring the first post-sequence padding position as EOS while excluding subsequent padding positions. Negative log probabilities of valid targets from the second token onward are summed, divided by total valid target count, and exponentiated; GPT-2 Large scores batches of 8 in FP32 with FP32 metric accumulation. Per-sequence unigram entropy in nats is computed from original BERT token frequencies and averaged across the 1,024 samples.

\paragraph{Representation diagnostics.}
For an embedding table $M\in\R^{V\times d}$ with row mean $\mu=\frac{1}{V}\sum_{v=1}^V m_v$ and centered matrix $\bar M=M-\mathbf{1}\mu^\top$, let $\lambda_1\ge\cdots\ge\lambda_d\ge 0$ denote the eigenvalues of the centered scatter matrix $\bar M^\top\bar M$ and let $\tilde\lambda_k=\lambda_k/\sum_{j=1}^d\lambda_j$. The effective rank and top-1 eigenvalue share reported in Section~\ref{sec:embedding-results} are defined by the covariance spectral entropy exponential:
\[
 r_{\mathrm{eff}}(M)=\exp\!\left(-\sum_{k=1}^d \tilde\lambda_k\log\tilde\lambda_k\right),\qquad \text{top-1 eigenvalue share}=\tilde\lambda_1,
\]
with $0\log 0:=0$, so that $r_{\mathrm{eff}}(M)\in[1,d]$. Following \citet{langflow}, unit-sphere nearest-neighbor distance (NND) row-normalizes each token vector to $\hat m_v=m_v/\|m_v\|_2$ and reports the mean and median over the vocabulary of $\min_{w\neq v}\|\hat m_v-\hat m_w\|_2$. Lexical similarity benchmarks evaluate Spearman's $\rho$ between human ratings and cosine similarities (both raw and mean-centered) on all standalone uncased BERT WordPiece pairs covered by SimLex-999 (963/999) and WordSim-353 (329/353).

\section*{Appendix F\quad Sample diversity, repetition analysis, and qualitative samples}\label{app:qualitative}
\subsection*{F.1\quad Lexical diversity and repetition diagnostics}
Because generative perplexity alone can be lowered by mode collapse or repetitive text~\citep{scattractor}, Table~\ref{tab:diversity} audits lexical diversity and repetition across all 1,024 generated sequences for all three DecoDLM samplers alongside the official released LangFlow LM1B checkpoint under the shared seed-1 protocol. Following standard word-level diagnostics, decoded texts are segmented at special token boundaries (\texttt{[CLS]}, \texttt{[SEP]}, etc.) so no $n$-gram crosses a sentence-packing boundary, and lowercase alphanumeric words are extracted. Distinct-$n$ reports the pooled ratio of within-sample unique $n$-grams to total valid $n$-grams; repeated 4-gram fraction equals $1-\text{Distinct-}4$. Across all three samplers, DecoDLM maintains high $n$-gram diversity ($\text{Distinct-}2\ge 0.984$, $\text{Distinct-}4\ge 0.9993$), low 4-gram repetition ($\le 0.07\%$), and zero duplicate or empty samples, indicating that DecoDLM's low GenPPL is not driven by degenerate repetition.

\begin{table}[!htbp]
\centering
\scriptsize
\setlength{\tabcolsep}{4.2pt}
\caption{Lexical diversity and repetition diagnostics on LM1B (1,024 generated sequences, length 128, seed 1, shared evaluation protocol at the default budget of 128 from Section~\ref{sec:setup}; LangFlow evaluated from the official released checkpoint).}\label{tab:diversity}
\begin{tabular}{@{}lccccccc@{}}
\toprule
Model \& Sampler & GenPPL $\downarrow$ & Entropy & Distinct-1 $\uparrow$ & Distinct-2 $\uparrow$ & Rep.\ 4-gram $\downarrow$ & Top-word & Dup.\\\midrule
LangFlow (ODE, $T{=}1.0$) & 90.85 & 4.312 & 0.816 & 0.989 & 0.05\% & 0.062 & 0.0\%\\
LangFlow (SDE-ELF, $T{=}0.9$) & 74.05 & 4.259 & 0.799 & 0.988 & 0.02\% & 0.070 & 0.0\%\\
LangFlow (SDE-DDPM, $T{=}0.9$) & 58.93 & 4.254 & 0.797 & 0.986 & 0.04\% & 0.069 & 0.0\%\\\midrule
\textbf{DecoDLM (ODE, $T{=}1.0$)} & 78.26 & 4.302 & 0.805 & 0.989 & 0.02\% & 0.064 & 0.0\%\\
\textbf{DecoDLM (SDE-ELF, $T{=}0.9$)} & 64.51 & 4.221 & 0.785 & 0.986 & 0.03\% & 0.072 & 0.0\%\\
\textbf{DecoDLM (SDE-DDPM, $T{=}0.9$)} & \textbf{55.28} & 4.228 & 0.785 & 0.984 & 0.07\% & 0.070 & 0.0\%\\\bottomrule
\end{tabular}
\end{table}

\subsection*{F.2\quad Unpicked LM1B generation samples}
Table~\ref{tab:samples} displays the first three unpicked samples (indices 0--2, seed 1, length 128) generated by DecoDLM at the default budget of 128 under deterministic ODE ($T=1.0$) and re-noising SDE ($T=0.9$) sampling, preserving the packed \texttt{[CLS]} sentence boundary markers used during LM1B training.

\begin{table}[!htbp]
\centering
\scriptsize
\caption{First three unpicked unconditional LM1B samples (length 128, seed 1) from DecoDLM under deterministic ODE and re-noising SDE sampling.}\label{tab:samples}
\begin{tabular}{@{}p{1.65cm}p{14.2cm}@{}}
\toprule
Sampler & Generated text (128 WordPiece tokens, retaining packed \texttt{[CLS]} boundaries)\\\midrule
ODE \#0 & \texttt{[CLS]} life of shinyoshi mejia's mother and relatives of other victims, raising the possibility that foster slashed the cat's organs more than once after the killing itself. \texttt{[CLS]} however, in his letter, the inspector told lord healey that the `` substantially overestimate '' of the \pounds 40m needed to cover the mp's costs was also justified. \texttt{[CLS]} only 19 \% of those surveyed reported an increase in visiting staff while the remaining half reported a rise in international services. \texttt{[CLS]} `` the death toll comes with a number of miracles but we are keeping a precise figure on how many died, '' noble told reporters of unaca \texttt{[CLS]}\\
ODE \#1 & \texttt{[CLS]} u. s. government debt prices from traditionally low - yielding markets sends a message about improved financial stability. \texttt{[CLS]} the survey, conducted from april through june 2007, involved 17 montgomery county schools and 14 community leaders. \texttt{[CLS]} `` i understand the stuff under wraps, '' ogilvie said. \texttt{[CLS]} and remember that during the 1980s, if jonghaz's were shut out he would not be able to take over and convene the academy awards? \texttt{[CLS]} his star is going out. \texttt{[CLS]} cincinnati, may 26 ( upi ) - - john foster and john bowling were involved in a plot to get guns from car doors, police \texttt{[CLS]}\\
ODE \#2 & \texttt{[CLS]} customer service will be halted for as many hours as possible, and service scheduled for tomorrow will take only five minutes, '' the gm said as it reopen the dark and dusty part of its dealership. \texttt{[CLS]} ouryers is believed to be europe's largest listed bank since the acquisition of abbey in the late 1990s. \texttt{[CLS]} he said the fact that the officers were still alive was a `` liberation. '' \texttt{[CLS]} that sounds more like a little longer than the family's freeoced photobuckke. \texttt{[CLS]} nadal will however, hope to resolute in one of his finest first - round scores in his illustrious career \texttt{[CLS]}\\\midrule
SDE \#0 & \texttt{[CLS]} life of shinee mejia's mother and relatives of other victims, raising the possibility that foster slashed the cat's organs more than once after the killing itself. \texttt{[CLS]} then, in his book, was rep. joe biden also complained about `` overpanding '' of the \$ 1m needed to cover the governor's costs, and said, well, 80 \% of what he got was interest in closing them while the latter being needed to keep the state program. \texttt{[CLS]} `` the death toll comes with a number of factors but we are keeping a precise figure on how many died, '' he told reporters of tiqu \texttt{[CLS]}\\
SDE \#1 & \texttt{[CLS]} u. s. government debt prices from mostly low - yielding markets on a news about possible financial stability. \texttt{[CLS]} the survey, conducted from april to june 2007, looked at arlington county schools and s population candidates. \texttt{[CLS]} `` i think it was under way, '' ogilvie said. \texttt{[CLS]} and remember that during the 1980s, when hefmann's were shut out he would not be able to take over and convene the academy awards? \texttt{[CLS]} his star is running out. \texttt{[CLS]} dallas, may 26 ( upi ) - - the fort worth police team were involved in a plot to get guns from car doors, police \texttt{[CLS]}\\
SDE \#2 & \texttt{[CLS]} consumer protection program. \texttt{[CLS]} `` for two hours or so, the weather was there, we didn't know, '' said smith. \texttt{[CLS]} it's a good and important part of its readership. \texttt{[CLS]} ourhlis is believed to be iraq's longest paid soldier since the invasion of iraq in the early 1980s. \texttt{[CLS]} and he will say that the government is now interested in a `` state. '' \texttt{[CLS]} that sounds more like a bit longer than the family's hotoced photobuckke. \texttt{[CLS]} nadal, meanwhile, returns to resolute in one of his finest first - round scores in his illustrious career \texttt{[CLS]}\\\bottomrule
\end{tabular}
\end{table}

\FloatBarrier
\clearpage
\end{document}